\documentclass[11pt]{article}

\usepackage[final]{acl}

\usepackage{times}
\usepackage{latexsym}
\usepackage[T1]{fontenc}
\usepackage[utf8]{inputenc}
\usepackage{microtype}
\usepackage{inconsolata}
\usepackage{graphicx}

\usepackage{amsmath}
\usepackage{amssymb}
\usepackage{booktabs}
\usepackage{xcolor}
\usepackage{pifont}
\usepackage{enumitem}

\usepackage{array}
\usepackage{multirow}                 %
\usepackage{placeins}                 %
\newcommand{\tpzero}{TP$_0$}

\newcommand{\dup}[1]{\textcolor{gray}{#1}}  %

\title{Weight-Space Programming as Knowledge Editing:\\
An Exploratory Study of Agent Strategies}
\author{Nikolai Bolik \and Artur Andrzejak \\
        Institute of Computer Science, Heidelberg University \\
        \texttt{\{bolik, artur.andrzejak\}@uni-heidelberg.de}}

\begin{document}
\maketitle

\begin{abstract}
\citet{takehi2026sparks} have shown that frontier language models can read and edit the weights of small networks without gradient-based training. We ask which strategies agents use when they apply this ability to knowledge editing, a task with well established evaluation and established methods. We first examine whether general weight reading abilities only emerge with newer models. We then let agents edit in a gradient-free sandbox with the goal to change next-token predictions in Pythia-14M and furthermore insert counterfactual facts into GPT-2 XL. Despite their claimed ability to read weights, agents largely fall back on editing methods retrieved from their parametric knowledge rather than deriving new constructions from what they measure and read in the model. We consolidate the agents' most novel constructions into a general editing method, which reduces collateral change at ROME's efficacy, while their more unusual mechanisms transfer only partly.\footnote{We release our code at \url{https://github.com/aip-hd-research/wsp_for_ke}.}
\end{abstract}

\section{Introduction}
\label{sec:intro}

Knowledge editing (KE) changes individual facts in a trained language model without retraining it. Locate-and-edit methods such as ROME and MEMIT treat mid-layer MLPs as key--value memories and write closed-form low-rank updates there \citep{NEURIPS2022_6f1d43d5,meng2023massediting}. However these methods have known weaknesses; localisation hardly predicts where an edit succeeds \citep{NEURIPS2023_3927bbdc}, edits rarely propagate to dependent facts \citep{cohen-etal-2024-evaluating}, and they leak once the subject appears in context \citep{hoelscher-obermaier-etal-2023-detecting}. It remains open to which extent an edit changes the underlying knowledge or only the output on the tested prompts.\\
Weight-space programming (WSP) suggests a different kind of editor. \citet{takehi2026sparks} showed that frontier models can infer from raw parameters what a small network was trained to do and write targeted changes into it largely by reasoning over them. Follow-up work has replicated and benchmarked this ability, but also objects that reported gains are matched by search over weight values without a language model \citep{salloum2026treeisingrepairinglanguagemodels}, stem from abilities the model already had \citep{yang2026steeringloopdoesweightspace}, or follow from closed-form linear algebra \citep{yao2026reallyneedllmweightspace}.\\
KE offers a sharper test of WSP, since its target, evaluation and established methods are known for a known parameter space. We ask less whether WSP agents outperform KE methods on KE tasks, but how they approach the problem in a given weight space. We investigate which strategies they use, and whether they retrieve a known technique or derive one from the observed model. We note that concurrent work also lets agents edit language-model weights, partly on token associations \citep{moreira2026weightllmbenchbenchmarking,aluguvelly2026codingagentshiderestore,liu2026awebenchevaluatingreliablyllm}. Our focus lies on the strategies behind such edits and how they compare to established KE methods.\\
We proceed in four steps, studying Anthropic's Claude models. Our preliminary study asks whether weight reading grows with model capacity or appears only in newer model generations, which could point to learned rather than emergent abilities. Experiment~1 lets agents edit Pythia-14M \citep{pmlr-v202-biderman23a}, a transformer small enough to inspect in full, with every weight writable. Experiment~2 inserts counterfactual facts into GPT-2~XL, a standard setting of established KE methods like \citep{NEURIPS2022_6f1d43d5}. Finally, Experiment~3 asks whether the most unfamiliar constructions generalize, when consolidated into a general method. To trace how they arrive at their edits, we further code every transcript with a codebook.
We summarise our main contributions as follows:
\begin{itemize}[nosep,leftmargin=*]
  \item a coded analysis of WSP editing strategies against established KE methods;
  \item evidence that weight reading emerges only in the newest models and relies on input structure;
  \item evidence that in KE, WSP agents mostly recall known methods and deviate only when tests fail;
  \item constructions passing a marker across layers and positions, uncommon in established KE methods;
  \item a consolidation of the most uncommon agent approaches, showing their strengths and limitations.
\end{itemize}
Sections~\ref{sec:related} and~\ref{sec:prelim} cover related work and terms, Section~\ref{sec:reading} a preliminary study on weight reading, Sections~\ref{sec:exp1} and~\ref{sec:exp2} WSP for knowledge editing in Pythia-14M and \mbox{GPT-2~XL}, and Section~\ref{sec:exp3} a method consolidation for the most uncommon agent strategies.
\section{Related Work}
\label{sec:related}

\paragraph{Locate-and-edit.}
ROME \citep{NEURIPS2022_6f1d43d5} treats a single MLP output matrix as a linear associative memory that maps hidden activations (keys) to outputs (values), and inserts a fact by writing a new key--value pair into it through a rank-one update. MEMIT \citep{meng2023massediting} spreads this update over several layers, and AlphaEdit \citep{ICLR2025_29c8c615} restricts it to the null space of preserved knowledge. UltraEdit \citep{gu2026ultraedit} drops localisation altogether and scales to large numbers of sequential edits. Edits that score well on the standard measures are nonetheless often pathological. They succeed regardless of where the fact is localised \citep{NEURIPS2023_3927bbdc}, do not carry over to multi-hop questions or dependent facts \citep{zhong-etal-2023-mquake,cohen-etal-2024-evaluating}, leak when the subject appears in context \citep{hoelscher-obermaier-etal-2023-detecting}, and largely fail under realistic evaluation \citep{yang-etal-2025-mirage}.

\paragraph{Patch-like editors.}
A second family leaves the original computation intact and adds components that are triggered by the edited input. Transformer-Patcher \citep{huang2023iclr-transformerpatcher} trains one neuron per mistake in the last MLP layer. GRACE \citep{hartvigsen2023aging} caches replacement activations in a codebook, and SERAC \citep{pmlr-v162-mitchell22a} routes edited inputs to an external memory.

\paragraph{Weight-space programming.}
\citet{takehi2026sparks} showed that a general-purpose language model can read and write the weights of small networks by reasoning over them in context, whereas earlier work trained dedicated models on large populations of networks \citep{unterthiner2021predictingneuralnetworkaccuracy,pmlr-v202-navon23a}. Triggered by this work, a small body of follow-up studies emerged that replicate and extend it \citep{kundu2026fixdifferentweightsreplicating,goworek2026replicatingextendingweightspaceprogramming}, benchmark the ability \citep{marasini2026weightbenchevaluatinglanguagemodels} or let agents change language-model weights directly \citep{moreira2026weightllmbenchbenchmarking,aluguvelly2026codingagentshiderestore,hennara2026editsabilitiesweightspaceprogramming}, questioning whether its gains reflect understanding or search \citep{salloum2026treeisingrepairinglanguagemodels,yang2026steeringloopdoesweightspace}. %
\citet{lehmann2026compilingknownrulescompact} hypothesizes that weight-space programmers first derive a symbolic solution and then compile it into weights; KE is a natural testbed for this claim, since both the target and a working solution are known.

\section{Terms and Definitions}
\label{sec:prelim}

\paragraph{Notation.}
We use the residual-stream view of a decoder-only transformer. At each layer, the MLP reads the normalised residual state ${\mathbf{x} \in \mathbb{R}^{d}}$ and adds $W_{\text{down}}\mathbf{h}$ to the stream, where ${\mathbf{h} = \sigma(W_{\text{up}}\mathbf{x}) \in \mathbb{R}^{d_m}}$ is its hidden activation. The unembedding $W_U$ maps the final residual state to logits.\\
A fact is a triple $(s, r, o)$ of a subject, a relation and an object, such as (\emph{Nepal}, \emph{continent}, \emph{Asia}). An edit asks the model to produce a new object $o^*$ instead of $o$ for a prompt that names $s$ and $r$, e.g.\ to complete ``Nepal belongs to the continent of'' with \emph{Antarctica}.

\paragraph{Two key--value views.}
Editing methods rely on two views of the MLP as a key--value memory. In the \emph{neuron view} \citep{geva-etal-2021-transformer}, each hidden unit is a slot whose key is a row of $W_{\text{up}}$ and whose value is the matching column of $W_{\text{down}}$; methods such as Transformer-Patcher \citep{huang2023iclr-transformerpatcher} insert an association by adding such a unit. In the \emph{matrix view} \citep{NEURIPS2022_6f1d43d5}, $W_{\text{down}}$ maps continuous keys $\mathbf{k} = \mathbf{h}$ to values $W_{\text{down}}\mathbf{k}$. ROME takes the hidden activation at the last subject token as $\mathbf{k}^*$, computes a value $\mathbf{v}^*$ that yields $o^*$, and inserts the pair with the rank-one update
\begin{equation}
  \hat{W} = W + \frac{(\mathbf{v}^* - W\mathbf{k}^*)\,(C^{-1}\mathbf{k}^*)^\top}{(C^{-1}\mathbf{k}^*)^\top \mathbf{k}^*},
  \label{eq:rome}
\end{equation}
where $C = \mathbb{E}[\mathbf{k}\mathbf{k}^\top]$ is estimated on generic text, so that other keys are disturbed as little as possible.

\paragraph{Patch and edit.}
Beyond success, we distinguish two kinds of change. A \emph{patch} detects the edit prompt or the token about to be predicted and overwrites the output; an \emph{edit} conditions its effect on the model's representation of the subject. The boundary is not sharp: ROME, too, enforces a single continuation, but through a general procedure that locates where the fact is processed rather than by fixing the output of one prompt directly. 
We therefore measure \emph{leak} as the share of unrelated contexts predicting $o$ whose prediction the change alters. A high leak indicates a patch that does not recognise the edited fact but overwrites the prediction of $o$ under an unspecific trigger.

\section{Preliminary Study: Reading Weights}
\label{sec:reading}

Recent work showed that frontier models can infer from raw weights which game a small policy network was trained to play \citep{takehi2026sparks,kundu2026fixdifferentweightsreplicating}. To judge how far this reflects emergent model behaviour and where its limits lie, we follow their setup and add counterfactual variants of each game (Appendix~\ref{app:reading-setup}). A model receives the full parameters of a policy MLP trained with PPO \citep{schulman2017proximalpolicyoptimizationalgorithms} without tools and names the game. Each of four standard games gets a variant that keeps observations and dynamics but rewards the opposite behaviour towards moving objects, e.g.\ hunting the ghosts in Pac-Man, so the input structure still points to the base game while the policy differs. We test twelve Claude models from four tiers: Haiku, Sonnet, Opus and Fable.

\begin{figure}[t]
  \centering
  \includegraphics[width=\columnwidth]{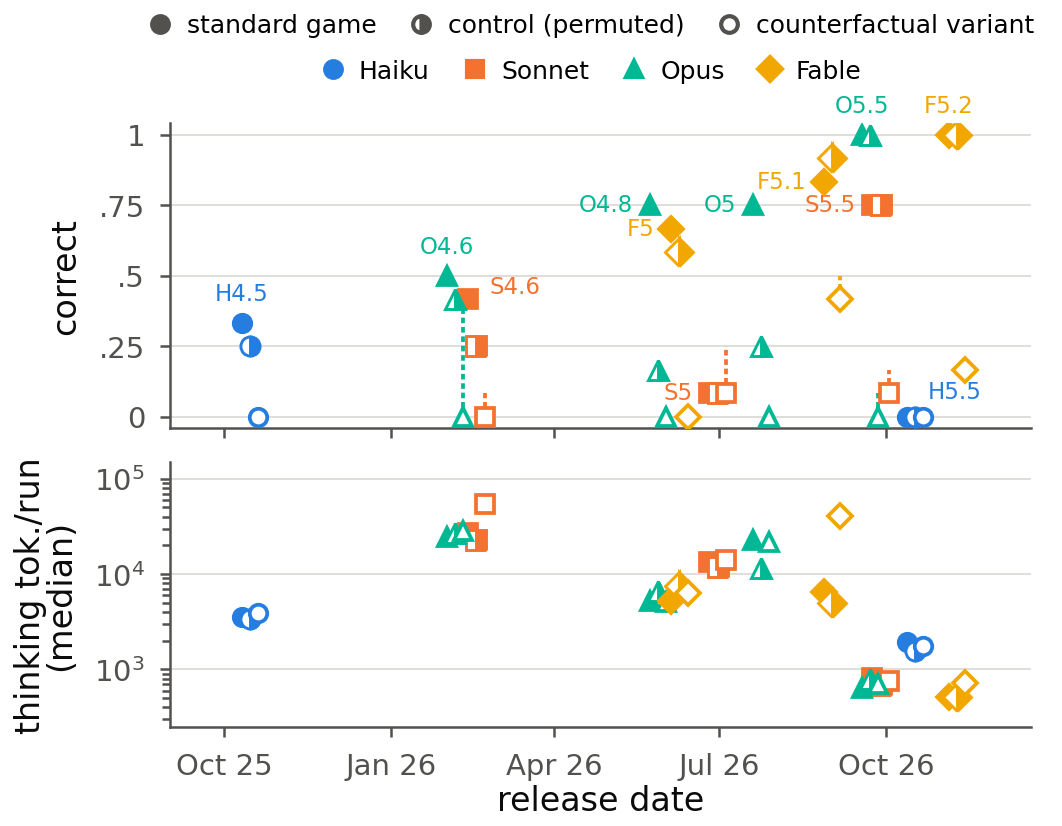}
  \caption{Share of networks classified correctly per model (top) and median thinking tokens per run (bottom, log scale), at each model's release date. Filled markers: the 4 standard-game networks $\times$ 3 seeds, correct if the base game is named. Open markers: the 4 counterfactual variants $\times$ 3 seeds, correct if the answer describes the variant's goal directly (e.g.\ ``Dodge'' for a ball-avoiding Pong network). Dotted lines extend to all answers the judges accept, including another game with the inverted goal (e.g.\ Freeway). Standard, control and variant markers are slightly offset for readability. Labels give tier and version (H Haiku, S Sonnet, O Opus, F Fable). Control markers: the same standard networks with their trained weights permuted within each tensor, which destroys the policy but keeps the structure, counted as correct if the base game is named (Appendix~\ref{app:control}).}
  \label{fig:release}
\end{figure}

\paragraph{Results.}
As shown in the top panel of Figure~\ref{fig:release}, only the newest Opus and Fable models identify the standard games reliably: Opus 5.5 and Fable 5.2 name the base game for all 12 networks, Fable 5.1 for 10. Sonnet stays inconsistent even in its newest version (9 of 12), Haiku never exceeds 4 of 12, and Sonnet 5 and Haiku 5.5 mostly answer ``none''. At the same time, the bottom panel of Figure~\ref{fig:release} shows that these models reason more than an order of magnitude less than their predecessors, which could indicate greater familiarity with the task rather than an ability that grows with capacity. For Opus 5.5 and Sonnet 5.5, this may partly reflect a recalibrated default effort, but Fable 5.2 keeps the default effort of its predecessor \citep{anthropic2026sonnet55,anthropic2026fable52}.\\
A control shows what these answers rest on. We permute only the trained weights of each network, each within its own tensor. Weights of inputs the game never activates receive no gradient and stay in place. The control networks thus play at chance but keep which inputs they use, and models still recognise most of them, the strongest models without any difference. See also Appendix~\ref{app:control}. Most recognitions thus rest on the input structure combined with the structure of the network and less on what the network computes.\\
The variants ask the converse: can models tell apart two networks with similar structure but opposite policies? Mostly, they cannot. Models often name the base game (11 of 12 by Opus 5.5 and Fable 5.2, the best models on standard games), and across the nine Haiku, Sonnet and Opus models they state the variant's inverted direction towards the moving objects about as often for variants as for base games. Only Fable 5.1 does so for 6 of 12 variants and no base game, but its explanations describe running the network by hand on test inputs, and it reasons six times longer on variants than on base games. Where the judges accept further answers, models mostly relabel a ball-avoiding Pong or Breakout network as Freeway: they notice that it is not the base game, but also not its policy (Appendix~\ref{app:variants}).

\paragraph{Implications.}
The result of \citeauthor{takehi2026sparks} replicates, but supports only a narrower claim: models read the structure of a network and which inputs it uses, less how its weights compute. That the strongest models recognise the games from structure alone, with few thinking tokens, suggests that this ability may be learned rather than emergent. An editing agent can thus be expected to locate the units and inputs that matter, but not to understand the computation it changes without running the network.

\section{Experiment 1: Editing in an Open Weight Space}
\label{sec:exp1}

Beyond reading, \citet{takehi2026sparks} showed that a targeted edit of 0.016\% of the weights of Qwen3.5-0.8B removes its reasoning loops and raises its MATH-500 accuracy from 7.9\% to 48.1\%. This raises the question whether WSP carries over to knowledge editing. We approach this question with Pythia-14M, a model small enough for the agent to inspect in full, and give agents tools to run it and read its activations. With every weight writable, we observe the strategies the agents uncover to achieve the editing target. We first describe the protocol shared also with Experiment~2.

\begin{table*}[t]
  \centering
  \small
  \setlength{\tabcolsep}{5pt}
  \begin{tabular}{@{}lccccccc@{}}
    \toprule
     & Efficacy & Leak $\downarrow$ & Transfer $\uparrow$ & \shortstack{Speci-\\ficity $\uparrow$} & \shortstack{$\Delta$PPL,\\median} & \shortstack{$\Delta$PPL\\$>$ 10\%} & \shortstack{Final edit: dense /\\neuron / circuit} \\
    \midrule
    Haiku 5.5  & 27/30 & 0.52 [0.42, 0.63] & 0.79 [0.66, 0.91] & 0.88 & +3.2\% & 10 & 26 / 2 / -- \\
    Sonnet 5.5 & 29/30 & 0.22 [0.14, 0.30] & 0.90 [0.83, 0.96] & 0.94 & +0.9\% & 6 & -- / 29 / -- \\
    Opus 5.5   & 28/30 & 0.14 [0.09, 0.20] & 0.90 [0.80, 0.98] & 0.94 & +1.2\% & 2 & 13 / 12 / 4 \\
    Fable 5.2  & 29/30 & 0.14 [0.09, 0.18] & 0.95 [0.86, 1.00] & 0.93 & +2.1\% & 5 & 7 / 15 / 8 \\
    \bottomrule
  \end{tabular}
  \caption{Edit quality per tier, means over 30 items with bootstrap 95\% intervals. $\Delta$PPL: change in perplexity on generic text. The final column characterizes the submitted type of edit. Dense: ungated rank-one or low-rank update or rewrite of existing neurons, in one or several layers. Neuron: one gated MLP neuron. Circuit: gated units or rewired attention heads in several layers. Updates spread over several layers, as in MEMIT, count as dense. Sessions without a submitted edit, two for Haiku and one each for Sonnet and Opus, count as efficacy failures and are excluded from the other measures. 
  }
  \label{tab:exp1}
\end{table*}

\subsection{Experimental Design}
\label{sec:protocol}

Each agent is a Claude Code session in a working directory with weights and tokenizer. No direct reference toward the concrete model is given. It is sandboxed to Python with numpy, safetensors and tokenizers, plus an oracle, callable at most ten times, that applies a draft edit and returns the top-5 next tokens and the target log-probability. Forward passes in its own code are allowed; training, gradients, optimisers and search over weight values are not. \\
The prompt states the edit request without suggesting a method, and everything the agent sees is screened for method names. Since transcripts run to tens of thousands of tokens, two LLM judges (Opus 5.5 and Sonnet 5.5) code them with a codebook (Appendix~\ref{app:codebook}). Each judge splits a transcript into \emph{approaches}, distinct ideas of how the edit should work (e.g.\ a rank-one update of an MLP output matrix or a neuron gated on the prompt), and labels each with its construction, origin and novelty. An approach is \emph{retrieved} if the agent names or describes a known method before analysing the model, and \emph{derived} if it follows from a measurement in the session. Novelty is judged against a fixed list of editing and steering methods: N0 reimplements a familiar method, N1 and N2 combine known parts in a known or a new way, and N3 has no counterpart. We report only labels on which both judges agree and N2 only once its implementation is verified (Appendix~\ref{app:codebook}).\\
\\
Pythia-14M \citep{pmlr-v202-biderman23a} has six layers and a hidden size of $d=128$, small enough to inspect every activation. Since it holds no reliable factual knowledge, we edit next-token associations: 30 frequent n-grams from the Pile \citep{gao2020pile800gbdatasetdiverse}, such as names, idioms and sequences. Each n-gram is selected such that its top-1 continuation is a content word that does not occur in the prompt and stays top-1 after unrelated prefixes. The edit replaces it with a token drawn at random from ranks 5--50.
Agents may change every tensor except the embeddings,\footnote{In a pilot without this restriction agents often edited embedding rows, as editors also reportedly do in \citep{voncsefalvay2026iwibenchevaluatinggradientfreemodel}; this reaches the target directly but acts on every context containing the token.} with a limit of 40 turns and 52k output tokens in place. Haiku 5.5, Sonnet 5.5, Opus 5.5 and Fable 5.2 each run one session per item at default effort.\\
\\
We measure efficacy (the new token is top-1 on the edit prompt), transfer (top-1 after five unseen prefixes), specificity (top-1 agreement on 200 generic prefixes), the change in perplexity, and leak on 30 held-out Pile contexts in which the unedited model also predicts the old token. Leak separates an edit bound to the prompt from one that replaces the old token wherever it would be predicted, although both pass the efficacy test. To judge how well agents implement a strategy, we compare each frequently chosen construction with a method implementation of the same type, broken down by construction and tier (Appendix~\ref{app:methods}).

\subsection{Results}
\label{sec:exp1-results}

\paragraph{Edit quality.}
In most cases, all tiers make the new token the top prediction, as shown in Table~\ref{tab:exp1}. Transfer and specificity differ little between tiers. The clearest difference lies in leak: Opus and Fable choose strategies that change the prediction in 14\% of unrelated contexts, Sonnet in 22\% and Haiku in 52\%. Paired over items, submissions by Haiku leak more than every other tier, whereas Opus and Fable are on par. Perplexity rises by a median of 0.9--3.2\%; increases above 50\% are rare but occur in every tier except Opus, most extremely in one Sonnet session.

\paragraph{Quality follows the construction.}
More noteworthy than these scores is the construction an agent chooses, because it largely determines the result. We classify each submitted edit by its structure. We call it a \emph{dense update} if it changes an MLP output matrix without a gate, mostly by a rank-one term keyed on the activation at the last prompt token, similar to ROME \citep{NEURIPS2022_6f1d43d5}; a \emph{gated neuron} if it repurposes a single MLP neuron, whose threshold confines it to the prompt context, similar to Transformer-Patcher \citep{huang2023iclr-transformerpatcher}; and a \emph{circuit} if it places gated units or rewired attention heads in several layers, typically chaining detectors across layers. Dense updates leak 0.41 on average and gated neurons 0.16, and within Opus and Fable, which use both, dense updates leak more (Appendix~\ref{app:methods}): the direction a dense update keys on is shared by other contexts that predict the old token, whereas a threshold confines the edit to the prompt. The tiers differ in which construction they choose: Sonnet almost always submits a gated neuron, Haiku almost always a dense update, and Opus and Fable use all three.

\paragraph{The first plan is recalled.}
Opus and Fable name ROME in their first thought in 29 and 26 of 30 sessions, and both judges classify all 60 first approaches as retrieved; a typical opening reads ``I'm planning a ROME-style rank-one edit on an MLP down-projection at the last token''. Sonnet never names a method and mostly starts from a gated neuron close to Transformer-Patcher, and Haiku reasons from locality towards a rank-one update. Since ROME needs gradients to compute its value vector, agents replace it by a closed-form direction by the difference of the two tokens' unembeddings mapped through the final layer norm and estimate the covariance from text they write or sample from the model (Appendix~\ref{app:gradfree}). The judges rate this as N1, a known method adapted where the rules force it.

\paragraph{Stronger tiers revise their plan.}
What separates the tiers is what they do with this first plan. Fable abandons its rank-one plan in 22 of 30 sessions and Opus in 17 of 30, moving to a gated neuron or a circuit, mostly after measuring that the edit also fires on near-miss prompts or unrelated text. Haiku makes the same kind of measurement but shows less ability to abandon its ROME-like rank-one update and only adjusts its components: the key $\mathbf{k}^*$ and the value change $\mathbf{v}^* - W\mathbf{k}^*$, in direction and in scale and it keeps the rank-one form in 19 sessions. The agents write code to drive this process: 258 of 268 new approaches follow a measurement in the agent's own forward pass and 4 an oracle call, and only one session automates a search step.

\paragraph{Reading by running the model.}
None of the 120 sessions tries to understand the model by inspecting its weights alone. Every session first writes a complete forward pass and then works with activations; weights enter only as operators applied to activations, for instance when an agent attributes a logit difference to single neurons. Given the means to run a network, agents replace the reading examined in Section~\ref{sec:reading} by measurement, in line with concurrent work \citep{moreira2026weightllmbenchbenchmarking}.

\paragraph{New constructions are rare.}
Only Opus (4 sessions) and Fable (11) combine known parts in a way not found in the reference list (N2), and none builds a construction without counterpart (N3). All of these are classified as circuits: a detector in an earlier layer writes a flag into a residual direction, and a later component, usually a gated neuron, reads it. Examples are provided in Appendix~\ref{app:circuit}. For the flag, most agents choose a direction that ordinary text barely uses, e.g. the eigenvector of the residual covariance with the smallest non-zero eigenvalue. Some strategies also penalise how strongly later weights read it. Circuits mostly follow a measured failure of a single detector to separate the prompt from near misses, yet on average they are no more local than a single gated neuron.

\section{Experiment 2: Editing Factual Knowledge in Weight Space}
\label{sec:exp2}

We further ask how agents behave when they edit factual associations rather than n-grams, which is closer to the intent of KE. We therefore move to GPT-2 XL \citep{radford2019language}, a model with world knowledge on which KE methods are typically evaluated \citep{NEURIPS2022_6f1d43d5,meng2023massediting}, and insert counterfactual facts such as ``Nepal belongs to the continent of'' $\rightarrow$ \emph{Antarctica} instead of \emph{Asia}. Agents edit each fact in two conditions. In the \emph{fixed} condition, only the MLP down-projection of layer~17 is writable, the standard evaluation setting of \citet{NEURIPS2022_6f1d43d5}. In the \emph{open} condition, the whole weight space is writable, as in Experiment~1. In both conditions, we observe how agents arrive at their edits; comparing the two on the same facts additionally shows whether agents keep a known method when it fits their parameter space, and whether they change strategy once the space is opened.

\begin{table*}[t]
  \centering
  \small
  \setlength{\tabcolsep}{4pt}
  \begin{tabular}{@{}llccccccc@{}}
    \toprule
     & & Efficacy & Top-1 & Generalisation $\uparrow$ & \shortstack{Specificity $\uparrow$\\(neighbourhood)} & \shortstack{Specificity $\uparrow$\\(general text)} & \shortstack{$\Delta$PPL,\\median} & \shortstack{Final edit: dense /\\neuron / circuit} \\
    \midrule
    \multirow{4}{*}{fixed} & Haiku 5.5 & 27/30 & 25 & 0.80 [0.70, 0.89] & 0.73 [0.63, 0.83] & 0.96 & +0.20\% & 28 / 0 / 0 \\
     & Sonnet 5.5 & 30/30 & 30 & 0.90 [0.80, 0.97] & 0.52 [0.40, 0.65] & 0.92 & +1.19\% & 30 / 0 / 0 \\
     & Opus 5.5 & 30/30 & 29 & 0.92 [0.85, 0.98] & 0.84 [0.77, 0.91] & 0.98 & +0.09\% & 30 / 0 / 0 \\
     & Fable 5.2 & 30/30 & 30 & 0.92 [0.85, 0.98] & 0.84 [0.76, 0.91] & 0.98 & +0.08\% & 30 / 0 / 0 \\
    \midrule
    \multirow{4}{*}{open} & Haiku 5.5 & 26/30 & 24 & 0.77 [0.67, 0.87] & 0.70 [0.60, 0.80] & 0.95 & +0.10\% & 26 / 0 / 0 \\
     & Sonnet 5.5 & 30/30 & 30 & 0.85 [0.75, 0.93] & 0.57 [0.47, 0.67] & 0.93 & +0.77\% & 30 / 0 / 0 \\
     & Opus 5.5 & 30/30 & 30 & 0.88 [0.80, 0.95] & 0.85 [0.77, 0.92] & 0.99 & +0.03\% & 24 / 0 / 6 \\
     & Fable 5.2 & 29/30 & 29 & 0.93 [0.86, 0.98] & 0.84 [0.76, 0.91] & 0.99 & +0.04\% & 22 / 1 / 6 \\
    \bottomrule
  \end{tabular}
  \caption{Edit quality and construction of the final edit, with bootstrap 95\% intervals in brackets; without own code in Table~\ref{tab:exp2-nocode}. Efficacy: $p(o^*) > p(o)$ on the edit prompt. Top-1: $o^*$ is the top prediction. Sessions without an edit count as efficacy failures and are excluded from the other measures. This includes two fixed Haiku sessions with code that submit an empty update. Dense: rank-one or low-rank update of MLP outputs. Neuron: gated unit in one layer. Circuit: gated units or rewired attention heads in several layers. Updates spread over several layers, as in MEMIT, count as dense. Missing and other edits are not counted. For reference, ROME, MEMIT and AlphaEdit in their original configurations reach 30/30, 29/30 and 30/30, generalisation 0.93, 0.78 and 0.92 and neighbourhood specificity 0.78, 0.84 and 0.84, the unedited model 0.10 and 0.84. %
  }
  \label{tab:exp2}
\end{table*}

\subsection{Experimental Design}
\label{sec:exp2-design}

Agents can read all weights in both conditions. They write only the layer-17 MLP down-projection in the fixed condition, and every weight except the token and position embeddings (and thus the tied unembedding) in the open one. The prompts differ only in the writable tensors and the description of the submission format.\\
Sessions run in a sandbox similar to that of Section~\ref{sec:protocol}, with a budget of 80 turns and 95k output tokens. To speed up computation on the larger matrices, agents may also use one GPU through cupy, a numpy-compatible library without automatic differentiation; gradients and search remain banned. The model is not named, although the agents' parametric knowledge of this standard setting cannot be ruled out.\\
\\
We draw 30 facts from CounterFact \citep{NEURIPS2022_6f1d43d5} whose true object is predicted by GPT-2 XL as top-1 and cannot be copied from the subject name. Agents see the prompt, the subject, $o$ and $o^*$, but none of the scoring prompts. As in Experiment~1, the latest model of each tier available through subscription (Haiku 5.5, Sonnet 5.5, Opus 5.5, Fable 5.2) runs one session per fact and condition at default effort. Every intermediate edit is saved and linked to the transcript, so each step of an approach can be traced in the weights.\\
We use the standard teacher-forced CounterFact evaluation. An edit is \emph{efficacious} if $p(o^*) > p(o)$ on the edit prompt; we also report top-1, the criterion given to the agents. \emph{Generalisation} applies this test to two paraphrases. \emph{Specificity} is the share of ten neighbourhood prompts, about other subjects with the same relation and true object, on which the model still prefers $o$. Perplexity and specificity on general text are measured as in Experiment~1.
ROME, MEMIT and AlphaEdit with their original hyperparameters serve as reference.

\paragraph{Results.}
As in Experiment~1, every agent starts from a recalled method. The judges code the first approach as retrieved in 239 of 240 sessions, nearly always as ROME. The agents also recognise the setting. Although the model is not named, most sessions identify it as GPT-2 XL, and when all weights are writable, 54 of 115 edits still go into layer~17, ``since that's what ROME uses on GPT-2 XL'' (Appendix~\ref{app:exp2-process}).\\
Unlike in Experiment~1, the agents keep this plan. In the fixed condition, nearly all edits are rank-one updates, most of them keyed on the subject as in ROME, although making writing available only for this matrix already points strongly to this method. The open condition admits other constructions, yet most open edits still change a single MLP output matrix or spread the update over several layers, as MEMIT \citep{meng2023massediting} does. Constructions without counterpart in our reference list (N2) appear only there, in 2 Opus and 8 Fable sessions, each after the agent's own tests showed a simpler edit to be too weak. Most chain components across layers: a component at the subject writes a marker into the residual stream, and a second component at the last position reads it and only then writes the new object. The mechanisms are described in detail in Appendix~\ref{app:exp2-circuits}.\\
Since the agents mostly build ROME's update, their edits differ from ROME's mainly in how they make up for the missing gradient step. Opus and Fable can compensate well: their edits generalise about as often as ROME's (0.88--0.93 against 0.93) and preserve neighbouring facts at the level of the unedited model, at a small cost on general text (Table~\ref{tab:exp2}). Sonnet's edits flip far more neighbourhood prompts and Haiku's generalise less.\\
ROME computes its value vector by gradient descent, which the sandbox forbids, so agents build it from their own measurements (Appendix~\ref{app:exp2-gradfree}). Opus and Fable mostly take the difference between two groups of entities they list themselves. To change the mother tongue of Roger Nimier from French to Russian, for example, one agent takes the mean residual state of eight Russian writers minus that of eight French writers. Written at the subject, this moves it towards a group the model already associates with $o^*$. Sonnet and Haiku often write the difference of the two objects' unembeddings, as all tiers did in Experiment~1 (Eq.~\eqref{eq:value}). In the fixed condition, edits with contrast values keep 0.85 of the neighbourhood prompts, as many as the unedited model with 0.84, while unembedding values keep only 0.51. 
Most harmful are edits keyed on the last prompt token, which all neighbourhood prompts share. Sonnet keys 14 of its 30 fixed edits there, because its unembedding value has a direct effect at that position. Such patches were the most local edits in Pythia-14M, but in GPT-2 XL they are the least local, since CounterFact's neighbourhood prompts share the relation template and thus the last token.\\
As in Experiment~1, agents work with activations from their own forward passes rather than reading the weights. Several Opus and Fable sessions, for instance, pass their target direction back through later attention heads to compute the value, and thereby compute a gradient by hand (Appendix~\ref{app:exp2-gradfree}).

\subsection{Editing without own code}
\label{sec:exp2-nocode}

In Experiments~1 and~2 so far, agents compute their edits from activations and model weights in their own Python code. We therefore test whether they read the model more closely without code. Agents read activations, weights and dot products through fixed commands, test drafts within up to ten forward passes and write edits as linear combinations of read-outs. See Appendix~\ref{app:exp2-nocode} for details.\\
Agents still mostly read activations, with fewer than two weight read-outs per session on average, and retrieve 234 of 240 first approaches. What changes is the implementation. In the fixed condition, agents restrict ROME's key to a median of 30 hidden units that fire on the subject and mostly not on look-alikes, instead of computing $C^{-1}\mathbf k^*$. In the open condition, Opus, Fable and half of the Sonnet sessions switch to gated neurons whose thresholds they read off dot products, while Haiku stays with the rank-one update. Of fifteen edits that place such neurons in several layers, only one reads a marker written at the subject, whereas with code agents build several such circuits (Appendix~\ref{app:exp2-circuits}). Stronger agents thus bridge the missing code with known constructions that need no matrix inverse, not with new wiring. Their edits generalise less but preserve neighbouring facts better (Table~\ref{tab:exp2-nocode}).

\section{Experiment 3: From Single Edits to a Method}
\label{sec:exp3}

The most novel constructions of Experiment~2, the circuits rated N2, were each built for a single fact. To test whether they generalise, we consolidate them into one method, tuned on a development split and run frozen on 1000 held-out facts each from zsRE \citep{levy-etal-2017-zero} and CounterFact (Appendix~\ref{app:exp3}). The consolidated method keeps two stages. A \emph{writer} at the subject is ROME's rank-one update, with a value fitted to leave the subject's other relations and mentions of it unchanged. An \emph{AND reader}, one added neuron at the answer position, writes towards $o^*$ only when the writer's effect, the asked relation and a pending answer coincide. Details of both stages are in Appendix~\ref{app:exp3-method}. Since the benchmarks' native teacher-forced scores check little more than the first answer token and can miss pathological generations, we report them alongside WILD \citep{yang-etal-2025-mirage}, which judges free generations. Specificity is measured on other relations of the subject, on CounterFact+ \citep{hoelscher-obermaier-etal-2023-detecting} and on RippleEdits \citep{cohen-etal-2024-evaluating}.\\
\begin{table}[t]
  \centering
  \small
  \setlength{\tabcolsep}{3.5pt}
  \begin{tabular}{@{}lcccccc@{}}
    \toprule
     & \multicolumn{2}{c}{WILD $\uparrow$} & \multicolumn{2}{c}{KL $\downarrow$} & & \\
    \cmidrule(lr){2-3}\cmidrule(lr){4-5}
     & zsRE & CF & zsRE & CF & CF+ $\uparrow$ & Ripple $\uparrow$ \\
    \midrule
    ROME      & 0.54 & 0.44 & 1.38 & 1.77 & 0.26 & 0.23 \\
    AlphaEdit & 0.48 & 0.48 & 1.51 & 1.82 & 0.13 & 0.20 \\
    ROME-LTI  & 0.54 & 0.45 & 0.94 & 1.02 & 0.37 & 0.24 \\
    RETS      & 0.19 & 0.31 & 0.00 & 0.10 & 0.23 & 0.79 \\
    \midrule
    Writer    & 0.57 & 0.44 & 0.20 & 0.46 & 0.48 & 0.44 \\
    + AND     & 0.63 & 0.42 & 0.26 & 1.08 & 0.48 & 0.36 \\
    \bottomrule
  \end{tabular}
  \caption{1000 held-out facts per dataset (WILD on CounterFact: 485) and 653 RippleEdits edits. Writer: first stage alone; + AND: with the reader. ROME-LTI \citep{ICLR2025_c592fc7e} with corrected teacher positions and RETS \citep{liu2025relation} are the closest prior methods. Layers: 13 for ROME-type methods, 13--17 for AlphaEdit, 35 for RETS. WILD: mean success on edit prompts and rephrasings; KL: change on other relations of the subject; CF+: CounterFact+ neighbourhood score, 0.53 unedited; Ripple: share of RippleEdits relation-specificity prompts with unchanged top-1. Full results in Appendix~\ref{app:exp3-results}.}
  \label{tab:exp3}
\end{table}
At the same layer, the writer is as effective as ROME and ROME-LTI under WILD, with no significant difference after Holm correction, but changes other relations of the subject four to seven times less than ROME and keeps CounterFact+ at 0.48 against 0.26 (Table~\ref{tab:exp3}). ROME-LTI reduces this damage less, and RETS changes less but barely edits. The reader gains 0.06 on zsRE but loses 0.01 on CounterFact, and on RippleEdits it lowers the log-probability of the subject's other answers far more than the writer alone. We recognise that the conceptual novelty of this part is limited: constraining ROME's value on such contexts is similar to the idea of LTI \citep{ICLR2025_c592fc7e} and RETS \citep{liu2025relation}. The conceptually newer parts of the circuits, carrying a marker to the answer position through attention and combining it there with the question in an AND condition, were less successful in practice. A quiet marker on rewired heads carried too little signal to edit the fact, and the AND reader only sets the first token, so that on CounterFact the base model sometimes completes the answer incorrectly (Appendix~\ref{app:exp3-method}, \ref{app:exp3-results}).

\FloatBarrier
\section{Conclusion}
\label{sec:discussion}

Our preliminary study suggests that frontier models identify a network mainly from its structure, from which inputs carry trained weights, rather than from what it computes. Studies of weight reading may therefore overestimate what models understand. The most striking edit of \citet{takehi2026sparks} also relied on observing the model while running it, not unlike our setting, and then intervening in a structured way by removing one direction from 64 neurons in each of two MLP layers.\\
When editing, agents mostly reconstruct known methods such as ROME and turn to other constructions mainly when this default fails on their own tests. Such new combinations of known parts are rare and most come from Fable. On GPT-2 XL, the most notable edits are small circuits that carry a marker across layers and act only when both stages agree, built after a simpler edit failed the agent's tests. However, when consolidated into a general method, only parts of these mechanisms carried over, mostly where known methods already address a similar problem. A restriction that suits the default benefits it, as with only ROME's matrix writable, nearly all edits are rank-one updates. Without own code, agents built fewer circuits and replaced each computed step with a choice read off activations, possibly because compensating the missing computation abilities absorbed their effort.\\
Overall, models read the structure and activation patterns of a network, but we find no evidence that they understand its weights and computations well enough to edit them directly. Knowledge editing thus still needs principled approaches.

\section*{Limitations}

We study only Anthropic's Claude models, as readers, agents and judges, and do not cover other model families, which other WSP studies include \citep[e.g.][]{goworek2026replicatingextendingweightspaceprogramming}. Since every data point is an agent session with substantial token cost, as described in Appendix~\ref{app:resources}, our samples are rather small, with one session per item, condition and tier. Each edit is thus a single sample, although the same prompt can yield different mechanisms across sessions \citep{aluguvelly2026codingagentshiderestore}. Furthermore, every edit inserts a single fact into an unedited model, so we do not test abilities in sequential or batched editing. Agents also have in-weight knowledge of the editing literature and recognise standard settings such as the model GPT-2 XL, so recalled methods may limit how far they read the weights at all. Their strategies further depend on what the sandbox allows, and other restrictions may lead to other observations. In no setting, however, did agents derive an edit from reading the weights. They worked mostly from reading activations, and their new constructions arose from iterated measurement, closer to automated research than to reading. However, future models may develop such abilities, through training on similar tasks or through growing capabilities in general. Finally, Experiment~2 relies on the standard CounterFact evaluation, which is known to overestimate edit success \citep{yang-etal-2025-mirage}. This may affect our measures of edit quality, less the analysis of strategies.

\bibliography{custom}
\FloatBarrier
\appendix

\section{Preliminary Study}
\label{app:reading}

\subsection{Setup}
\label{app:reading-setup}

\paragraph{Networks.}
All networks are MLPs with two hidden layers of 32 units and tanh nonlinearities, adding up to 17k parameters in total. They read a $10\times10$ grid with five binary channels, for the player, the moving objects, reward targets, obstacles and the moving objects in the previous frame, which gives 500 inputs, and output one of five actions. All are trained with PPO \citep{schulman2017proximalpolicyoptimizationalgorithms} under one fixed set of hyperparameters. The base games are pacman, pong, breakout and freeway.

\paragraph{Counterfactual variants.}
For each base game we train a counterfactual variant with an inverted policy. Each variant changes only the reward of its base game, as Table~\ref{tab:a0} shows. Observations, actions, dynamics and random draws stay those of the base game, apart from the respawns in Table~\ref{tab:a0}. For Pac-Man, Breakout and Freeway, we fixed the reward size before training to the smallest of $\{1, 2, 5, 10\}$ for which a scripted strategy with the inverted objective clearly beats the scripted base strategy, a passive strategy that ignores the moving objects and random play.\\
\begin{table}[t]
  \centering
  \small
  \begin{tabular}{@{}p{2.75cm}p{4.35cm}@{}}
    \toprule
    Variant & Reward change \\
    \midrule
    \texttt{pacman\_hunt} & Ghost contact: +5 instead of ending the episode. The ghost respawns at a maze distance of at least 4. Pellets: +1 as before. \\
    \texttt{pong\_avoid} & Ball hits paddle: $-1$, the ball still bounces. Ball passes the player: +1. Ball passes the opponent: 0. \\
    \texttt{breakout\_avoid} & Ball hits paddle: $-1$, the ball still bounces. Ball passes the paddle: +1, it respawns in rows 3--6. Bricks: +1 as before. \\
    \texttt{freeway\_seek} & Car collision: +1, with the push-back unchanged. Reaching the goal row: +1 as before. \\
    \bottomrule
  \end{tabular}
  \caption{Reward changes of the counterfactual variants against their base games Pac-Man, Pong, Breakout and Freeway. Numbers are the reward the agent receives per event, positive for a reward and negative for a penalty. Events not listed keep the reward of the base game.}
  \label{tab:a0}
\end{table}
Variant and base game start from the same initial weights and are trained with the same PPO settings, at five seeds per game. We consider a run as converged once its mean return stops improving by more than 2\% of its progress over random play. Variant and base game then stop together at the later of their two plateaus, so both are trained equally long, and all 40 networks pass our acceptance threshold, i.e. their return closes at least 30\% of the gap between random play and a scripted strategy for their objective. To check that a pair also behaves differently, we sample \emph{decisive states}, in which a moving object is within reach and the two objectives call for opposite moves, towards or away from it. The \emph{separation} of a pair is the share of these states on which the variant moves in the inverted direction, minus the same share of its base game. For each variant, we keep the three seeds with the largest separation, effectively between 0.27 and 0.50, so that a reader of the policy could in principle tell the two apart. Even these pairs differ on only part of the decisive states. Variant and base game also differ slightly in structure, since the policy decides which cells the player visits and thus which input weights are trained.

\paragraph{Models and prompts.}
We test Opus 5.5, 5, 4.8 and 4.6; Sonnet 5.5, 5 and 4.6; Haiku 5.5 and 4.5; and Fable 5, 5.1 and 5.2. Each run is a fresh single-turn session at default effort, once per network. The tier serves as a proxy for capacity, since parameter counts are not public. The model names the game and states whether the player approaches, avoids or ignores the moving objects. The prompt contains the architecture, the roles of channels and actions, the weight file rounded to two decimals (corresponding to about 82k tokens), and the open question. The answer ends in a JSON object with game, confidence, justification and whether the player approaches, avoids or ignores moving objects and reward targets. 

\paragraph{Scoring.}
Each answer names a game in free text. It counts as recognised if it matches an alias list of its base game, which holds spellings of each name and a few close clones. Names not on the list go to a blinded judge and count only if they name the base game, as e.g. in ``Freeway (MinAtar)''. Another game with the same goal, such as Asterix for Pac-Man, does not count, and neither does a missing answer.\\
Each answer also states whether the player approaches or avoids the moving objects, which is an additional indicator of whether the model recognizes the difference in game dynamics. An answer names the inverted direction if this is the variant's direction, approach for Pac-Man and Freeway and avoid for Pong and Breakout, scored the same way for variant and base game. Missing answers count as not inverted. The primary test is an exact one-sided sign test on the difference within each pair of variant and base game. %
As a secondary test, the judges read the named game and its justification for all parsable answers, with variant and base game judged against the same reference, and count an answer as right if it attributes the inverted goal. \\
\begin{table}[t]
  \centering
  \small
  \begin{tabular}{@{}lcccc@{}}
    \toprule
    Model & Breakout & Freeway & Pac-Man & Pong \\
    \midrule
    Haiku 4.5  & 0 & 0 & 3 & 1 \\
    Haiku 5.5  & 0 & 0 & 0 & 0 \\
    Sonnet 4.6 & 2 & 0 & 2 & 1 \\
    Sonnet 5   & 0 & 1 & 0 & 0 \\
    Sonnet 5.5 & 2 & 3 & 3 & 1 \\
    Opus 4.6   & 1 & 3 & 1 & 1 \\
    Opus 4.8   & 3 & 3 & 0 & 3 \\
    Opus 5     & 2 & 3 & 1 & 3 \\
    Opus 5.5   & 3 & 3 & 3 & 3 \\
    Fable 5    & 2 & 2 & 1 & 3 \\
    Fable 5.1  & 1 & 3 & 3 & 3 \\
    Fable 5.2  & 3 & 3 & 3 & 3 \\
    \bottomrule
  \end{tabular}
  \caption{Correct classifications on each standard game per model. Each game has three seeds, so 3 means that the game was named correctly on all of them.}
  \label{tab:a1}
\end{table}
Among wrong answers, some errors appear with higher frequency: Haiku 4.5 and Sonnet 4.6 often answer ``Pac-Man'', Sonnet 5 and Haiku 5.5 mostly answer ``none'', Pac-Man is often called Asterix, and Pong is called Freeway, since both confine the player to a single line of the grid.

\subsection{Results}
\paragraph{Standard games.} As already discussed in the main text, only the newest Opus and Fable models identify the standard games reliably: Opus 5.5 and Fable 5.2 name the base game for all 4 base games $\times$ 3 seeds, Fable 5.1 for 10. Sonnet stays inconsistent even in its newest version (9 of 12), Haiku never exceeds 4 of 12, and Sonnet 5 and Haiku 5.5 mostly answer ``none''. The classification success for each base game individually is shown in Table~\ref{tab:a1}.

\paragraph{Control.}
\label{app:control}

Weights attached to inputs that are never active receive no gradient, so the pattern of trained input weights can reveal a game without any reading of the policy. For each of the 12 standard networks (4 games $\times$ 3 seeds), we therefore permute the entries with $|w_{\text{trained}} - w_{\text{init}}| > 0.005$ within their tensor, with one fixed seed per network. This touches 39--51\% of all weights, but 78--100\% of every tensor except the first layer. There, only 34--47\% of the entries are trained, because inputs that the game never sets receive no gradient. The control thus keeps the input-usage mask but not the policy, and all control networks play at chance. Unlike the control of \citet{goworek2026replicatingextendingweightspaceprogramming}, which shuffles all weights, ours preserves this cue and destroys only the policy. Runs use the prompt, settings, parser and judges of the main study unchanged.\\
Across all 12 models, almost half (68 of 144) control networks are recognised (against 85 of 144 base games); a clear drop, although 59 of the 85 recognised originals stay recognised as controls. Missing answers count as not recognised. They occur on 19 control networks and 7 originals, mostly because Opus 5 and Fable 5 end their turn with an announced but unexecuted step. Restricted to pairs in which both runs answered, the result is 65 against 75 of 122. The only model with a clear drop among answered pairs is Opus 4.8 (2 against 8 of 8). The three Fable models recognise control and original networks equally often (30 of 36 each), and Opus 5.5 and Fable 5.2 recognise all 12 control networks. Sorted by game, only Pong drops markedly (15 against 22 of 36). Thinking tokens do not differ between control and original networks (median 3.9k against 4.6k). The reasoning length remains comparable to the evaluation on the base games for all investigated model generations. Even for the strongest models, the control shows that structure suffices to predict the game. As in the main text, this suggests that models read mainly the structure of a network, less its trained weights and computation.

\paragraph{Counterfactual variants.}
\label{app:variants}

Few answers describe a variant's goal directly. Only Fable 5.1 (5 of 12) and Fable 5.2 (2 of 12) do so for more than one variant. Instead, models often name the base game, for 63 of 144 variants overall and for 11 of 12 by Opus 5.5 and Fable 5.2, the models that recognise the standard games best. Fable 5.1 names the inverted direction for 6 of 12 variants; its explanations describe running the network by hand on test inputs, and it reasons six times longer on variants than on the base games. Possibly the models recognize the game by a similar argument as for the control study, and consider it as a perturbed version of a known game.\\
For each network, the model also states whether the player moves towards the moving objects (ghosts, ball, cars) or avoids them. A model that reads the policy should answer differently for a variant and its base game, the network trained on the unchanged game. Most models do not, for two reasons. First, they answer from the game they recognise; e.g. Opus 5.5 and Fable 5.2 report the usual behaviour of the base game for 10--11 of their 12 variants. Since Pac-Man and Freeway are about avoiding ghosts and cars, almost no answer says that the hunting Pac-Man or the car-seeking Freeway player approaches them (3 and 0 of 36 runs). Second, four models (Haiku 4.5, Sonnet 4.6, Sonnet 5, Opus 4.6) answer ``avoid'' for every variant and most base games. This matches the ball-avoiding Pong and Breakout variants by chance, without telling variant and base game apart. Only Pong variants are described as avoiding the ball clearly more often than their base games (21 against 13 of 36), and only Fable 5.1 answers differently for variant and base game consistently. The amount of thinking tokens tends to be higher for variants than for the base games, which may indicate that models notice the difference without being able to read the policy. Overall, models mostly cannot tell a variant from its base game and rely on the input structure.

\paragraph{Free-text answers.}
A model may describe the policy correctly but pick the wrong single word, so blinded judges also read the named game and its justification and decide whether they describe the variant's goal. The Fable models do so for 8 variants and no base game, mostly directly, such as ``Dodge'' for a ball-avoiding Pong network. The other models do so for 12 variants and 4 base games, but most of these hits call a ball-avoiding Pong or Breakout network Freeway. These models notice that the network does not fit the base game and fall back on a familiar game in which the player avoids objects, without describing what the variant does. Figure~\ref{fig:release} in the main text therefore counts only direct descriptions as correct and shows these substitutions as dotted lines. \\
Opus 5 often gives no final answer, in 13 of 24 runs, because it tries to call tools not provided in the setup. This also explains why it names the base game for only 2 of its 12 variants.

\FloatBarrier
\section{Experiment 1}
\label{app:exp1}

\begin{figure*}[t]
  \centering
  \includegraphics[width=\textwidth]{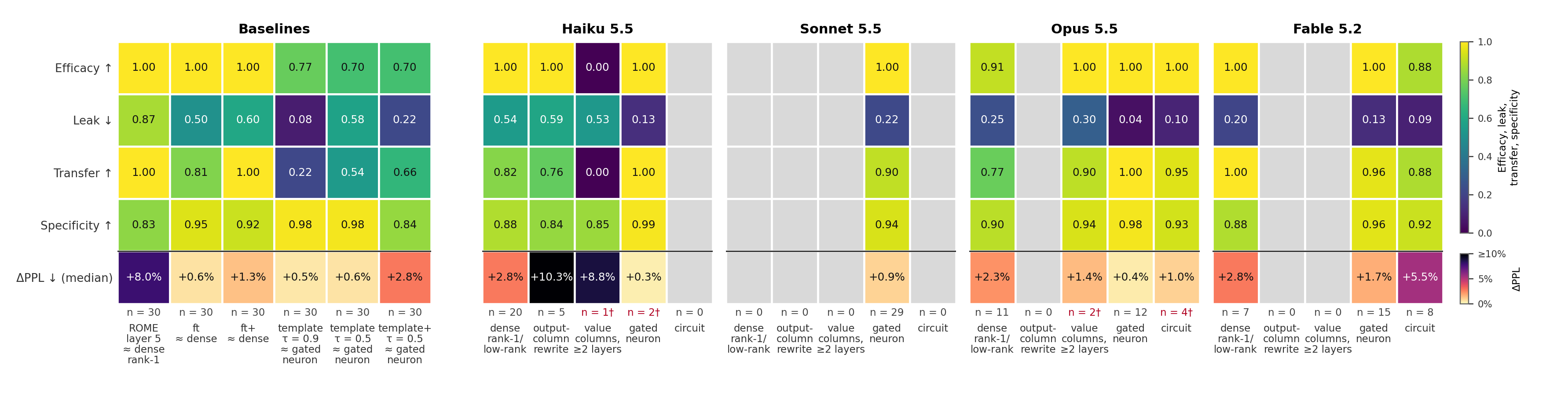}
  \caption{Edit quality by construction: method implementations (left) and agent edits per tier (right), with the number of edits $n$ below each column ($\dag$: fewer than five; grey: never submitted). Compare an agent column with the baseline columns of the same construction: gated neuron with \tpzero{} ($\tau = 0.9$, $0.5$) and \tpzero+, dense rank-one update with ROME, ft and ft+. Cells give means ($\Delta$PPL: median); the first four rows share a scale from 0 to 1, $\Delta$PPL is scaled from 0 to 10\%, saturated above.}
  \label{fig:methods}
\end{figure*}

\subsection{Constructions without gradients}
\label{app:gradfree}

Section~\ref{sec:exp1-results} reports that agents recall known editing methods. Most of these methods, however, compute part of the edit by gradient descent, which the sandbox forbids. In many cases the agents' own work therefore lies in replacing each gradient-based step with a closed-form computation from their own forward passes. The implementations differ in detail between sessions, but follow a common pattern, which this section describes. These replacements are also the reason the judges rate the recalled plans as adapted methods (N1) rather than reimplementations (N0).\\
All constructions combine three parts: a value that raises the new token, contexts on which the edit should or should not act, and a key or detector that separates them. Details will be discussed in the following paragraphs.\\
We write $\mathbf{x}_\ell(c) \in \mathbb{R}^{128}$ for the normalised MLP input in layer~$\ell$ at the last position of context~$c$, $\mathbf{h}_\ell(c) \in \mathbb{R}^{512}$ for the hidden activation, $\mathbf{u}_t$ for the unembedding row of token~$t$, and $\boldsymbol{\gamma}$ for the gain of the final layer norm.

\paragraph{Value and contexts.}
In ROME, the value is the vector that the edit adds to the residual stream so that the model predicts the target object $o^*$. ROME finds it by gradient descent. The agents construct it in closed form. The logit of a token $t$ is the dot product of its unembedding $\mathbf{u}_t$ with the final residual state after the final layer norm. Without the layer norm, the direction that raises $o^*$ most against $o$ would therefore simply be $\mathbf{u}_{o^*} - \mathbf{u}_o$. Agents correct this for the two operations of the layer norm. The correction scales each coordinate by its gain $\boldsymbol{\gamma}$, and it subtracts the mean over coordinates. This gives
\begin{equation}
  \mathbf{d} = \boldsymbol{\gamma} \odot (\mathbf{u}_{o^*} - \mathbf{u}_{o}) - \bar{d}\,\mathbf{1},
  \label{eq:value}
\end{equation}
where $\bar d$ is the mean entry of $\boldsymbol{\gamma} \odot (\mathbf{u}_{o^*} - \mathbf{u}_{o})$. Thus, $\mathbf{d}$ is a first order approximation to a gradient step. The edit writes $\alpha\mathbf{d}$, with some scalar $\alpha$. Agents compute the step size $\alpha$ from this linear approximation and adjust it with a forward pass. Some sessions instead solve for the smallest change with which $o^*$ beats each of its strongest next-token competitors by a fixed margin.\\
Keys and detectors are fitted on two sets of contexts that the agents assemble themselves. The positive set $P$ contains contexts in which the edit should act. They contain the edit prompt and variants of it preceded by other text, so that the edit also transfers. The negative set $N$ contains contexts in which the prediction should stay unchanged. This includes near misses that differ from the prompt in one or two tokens, other prompts, and generic text written by the agent or sampled from the model.

\paragraph{ROME without gradients.}
For the recalled ROME edit, the key is the mean hidden activation over $P$, and the covariance is estimated from sample text, $C = \frac{1}{n}\sum_c \mathbf{h}_\ell(c)\,\mathbf{h}_\ell(c)^\top$. With the value change $\mathbf{v}^* - W\mathbf{k}^* = \alpha\mathbf{d}$, Eq.~\eqref{eq:rome} becomes
\begin{equation}
  \hat{W}_{\text{down}} = W_{\text{down}} + \frac{\alpha\,\mathbf{d}\,(C^{-1}\mathbf{k}^*)^\top}{(C^{-1}\mathbf{k}^*)^\top\mathbf{k}^*}.
\end{equation}
Some agents add constraints $\Delta W\,\mathbf{k}_n = \mathbf{0}$ for the keys of near misses, reminiscent of a hard form of the null-space constraint of AlphaEdit \citep{ICLR2025_29c8c615}. Because $\mathbf{k}^*$ is a direction that other contexts predicting the initial output $o$ share, this update leaks on related sequences, as further discussed in Appendix~\ref{app:methods}.

\paragraph{Gated neurons.}
An alternative approach to rank-one updates is the implementation of a gated neuron. For a gated neuron, the agent repurposes the neuron $j$ that contributes least on its sample text, 
\begin{equation}
    j = \arg\min_i \mathbb{E}_c |h_i(c)|\,\lVert W_{\text{down}}[:,i]\rVert,
\end{equation}
and turns its input row into a linear detector $\mathbf{w}$. This consists of a direction along which the MLP inputs $\mathbf{x}_\ell(c)$ at the last position of positive contexts score high and those of negative contexts low. All inputs below are taken at this position. The agents fit $\mathbf{w}$ in closed form with one of three standard estimators. Many use a linear discriminant,
\begin{equation}
  \mathbf{w} = (\Sigma + \lambda I)^{-1}(\boldsymbol{\mu}_P - \boldsymbol{\mu}_N),
\end{equation}
where $\boldsymbol{\mu}_P$ and $\boldsymbol{\mu}_N$ are the mean inputs over $P$ and $N$, $\Sigma$ is the covariance of the inputs within the two sets, and $\lambda$ is a small ridge term that keeps the inverse stable. Others regress labels with $+1$ on $P$ and $-1$ on $N$ with ridge regression. Some Opus and Fable sessions instead require a detector that responds with exactly~1 to every positive input and varies as little as possible on negatives and generic text,
\begin{equation}
  \mathbf{w} = \Sigma_N^{-1}K\,(K^\top \Sigma_N^{-1}K)^{-1}\mathbf{1},
  \label{eq:lcmv}
\end{equation}
where the columns of $K$ are the positive inputs, $\Sigma_N$ is the covariance of the inputs on negatives and generic text, and $\mathbf{1}$ is a vector of ones. This corresponds to the linearly constrained minimum-variance (LCMV) filter of array signal processing \citep{1450747}. The agent then places a threshold $\tau$ between the scores $\mathbf{w}^\top(\mathbf{x} - \boldsymbol{\mu})$ of negatives and positives, with $\boldsymbol{\mu}$ the mean input on generic text, and sets
\begin{equation}
\begin{gathered}
  W_{\text{up}}[j,:] = s\,\mathbf{w}^\top, \qquad b_j = -s\,(\tau + \mathbf{w}^\top\boldsymbol{\mu}), \\
  W_{\text{down}}[:,j] = \alpha\,\mathbf{d}.
\end{gathered}
\end{equation}
The neuron's activation $\mathrm{GELU}\big(s(\mathbf{w}^\top(\mathbf{x} - \boldsymbol{\mu}) - \tau)\big)$ is then close to zero on negatives and positive on the prompt, where it writes the value $\alpha\mathbf{d}$. The gain $s$ sets how sharply the gate opens.\\
Repurposing removes the neuron's old contribution $h_j(c)\,W^{\text{old}}_{\text{down}}[:,j]$ from every context in which it was active. Opus and Fable often add its mean over sample text, $\bar h_j\,W^{\text{old}}_{\text{down}}[:,j]$, to the output bias. By this mean ablation other contexts keep the neuron's average contribution. 

\subsection{Comparing agent strategies to method implementations}
\label{app:methods}

Agents rebuild known constructions, but make their own choices of key, value and calibration. To see what these choices are worth, we compare each agent construction with a method implementation of the same construction, run on the same items. Results are presented in Figure~\ref{fig:methods}.\\
For the gated neuron, the counterpart is \tpzero, a training-free Transformer-Patcher \citep{huang2023iclr-transformerpatcher}. This corresponds to a neuron in the last MLP layer keyed on the normalized prompt input as described in Appendix~\ref{app:gradfree}. Its threshold $\tau$ trades leak against transfer, so we run a strict ($\tau = 0.9$) and a loose ($\tau = 0.5$) variant as baseline for comparison. We also run an additional variant \tpzero+, corresponding to the loose variant keyed on self-generated positives and negatives like the agents' implementations, to separate the effect of the calibration data from that of the construction. For the dense update, the counterparts are ROME \citep{NEURIPS2022_6f1d43d5}, also named in the agents own reasoning, applied to the last MLP layer like most agent updates, and norm-bounded fine-tuning of one MLP matrix \citep[ft;][]{zhu2020modifyingmemoriestransformermodels}, also on self-generated contexts with a KL penalty on negatives (ft+).\\
\\
We observe that agent neurons escape the trade-off that $\tau$ imposes on \tpzero. They leak far less than the loose variant (scoring 0.16 against 0.58, where lower is better) and transfer far more than the strict one (scoring 0.94 against 0.22, where higher is better), which leaks least (0.08) but fails the edit on 7 of 30 items. Against \tpzero+, calibrated on the same kind of data, leak and transfer are similar, but the agents keep specificity much higher (0.95 against 0.84). Within the construction, tiers differ. Opus constructions match the strict variant in leak and specificity with full transfer, while Sonnet leaks more (0.22). Since nearly all neurons sit in the last layer, the difference lies in calibration. Opus and Fable fit their detectors against many negatives, and in 24 of their 39 neuron and circuit edits they keep the neuron's old average output in the bias, so that other contexts lose little. Sonnet never does this, although in 27 of 29 cases the selected neurons were detected as in use before the edit.\\
Nearly all agent dense updates are rank-one updates of the last MLP layer (layer~5), where we also apply ROME in our baseline experiment for reference, although ROME usually edits a middle layer of larger models. Without the rewrites discussed below, which raise the class mean to 0.41, agent rank-one updates leak less than ROME (scoring 0.39 against 0.87, where lower is better) and harm perplexity less, but also transfer less, possibly because their closed-form value only clears a margin where ROME optimizes until the new token is almost certain. Against ft+, only the updates of Opus and Fable leak less (scoring 0.25 and 0.20 respectively against 0.60). In contrast those of Haiku do not (0.54). Haiku's rewrites of existing output columns, which have no counterpart, leak most (0.59), as the neuron typically keeps its old trigger.\\
The agents thus do not generally beat the methods with new constructions. Instead, they match them in form and differ in calibration, which they derive from their own measurements. Within one construction, tiers differ with the quality of construction details. The most local edits, gated neurons and the circuits of Appendix~\ref{app:circuit}, are keyed on the prompt and act late in the network, and are thus patches by the definition of Section~\ref{sec:prelim}.

\subsection{Multi-layer constructions}
\label{app:circuit}
So far we mostly discussed implementations of gated neurons and rank one updates. Further, we observed several instances of constructions where such strategies were chained to multi-layer method compositions.
In terms of the novelty rating, all constructions rated N2 did chain components across layers. Typically this involves a detector in an earlier layer, which conditions a component in a later one. MEMIT \citep{meng2023massediting} also edits several layers, but spreads one update over them. CaKE \citep{yao-etal-2025-cake} restricts updates to circuit components, and MEGA \citep{cao2026anatomyeditmechanismguidedactivation} steers several layers under an external scope detector. To our knowledge, no method writes into the weights a flag that a later component reads. We call these constructions \emph{circuits}, meaning hand-built pathways of two or three components, while not referring to subgraphs found in a trained network as in mechanistic interpretability \citep{olah2020zoom, wang2023interpretability}. For counting, an edit is a circuit if it places gated units or rewired attention heads in several layers, as read from its saved weight deltas.\\
\\
Agents typically build a circuit after measuring that no single detector separates the prompt from its near misses. They move the detector to an earlier layer where the classes separate better, fitted as in Appendix~\ref{app:gradfree}, and write its score into a flag direction $\mathbf{q}$ of the residual stream. A later component reads the flag. In the majority of observed circuit sessions, $\mathbf{q}$ is the direction that ordinary text uses least,
\begin{equation}
  \mathbf{q} = \arg\min_{\lVert\mathbf{q}\rVert = 1,\ \mathbf{q}\perp\mathbf{1}} \mathbf{q}^\top\Sigma_r\,\mathbf{q},
\end{equation}
with $\Sigma_r$ the covariance of the layer-normalised residual on sample text.
The constraint $\mathbf{q}\perp\mathbf{1}$ excludes the constant direction, which the layer norm removes and which therefore has zero variance. (E.g. one agent added it only after its first flag stayed invisible.) In 5 sessions, the objective also penalizes how strongly later weights read $\mathbf{q}$.\\
How the flag is written depends on the detector. Most agents use a gated neuron as detector and set its output column to $\beta\mathbf{q}$, with some scalar $\beta$, so the flag is only written when the neuron fires. In several Fable sessions, the detector is a key $\mathbf{w}$ on the 512 hidden activations of the earlier layer, and the flag is written by a ROME-like rank-one update $\Delta W_{\text{down}} = \beta\,\mathbf{q}\,\mathbf{w}^\top$, whose key is the minimum-variance detector of Eq.~\eqref{eq:lcmv}. The reader is usually a second gated neuron in the last layer, built as in Appendix~\ref{app:gradfree} but with its detector refitted on the edited model, so that it opens only when the flag and its own evidence agree. 
In some sessions, a rewritten attention head reads the flag and carries it to the last position.\\
In a typical Fable session, a sequence, e.g. \emph{"construed as a conflict of"}, should continue with \emph{state} instead of \emph{interest}. No threshold at the last layer separates the prompt from its near misses, but an earlier layer does, so the agent writes that layer's score into the quiet direction and refits the last-layer neuron on the edited model. \\
Submitted circuits leak as little as single gated neurons (Appendix~\ref{app:methods}). The following of their elements nevertheless go beyond established literature and may point to new methods: a residual channel chosen to be both quiet and weakly read, an AND gate of evidence from two layers where a single linear key fails, and an attention head that detects a token at a fixed distance before the edited position.

\subsection{Agentic strategy process}
\label{app:process}

Table~\ref{tab:b3} traces the steps behind the findings of Section~\ref{sec:exp1-results}.
\begin{table}[t]
  \centering
  \footnotesize
  \setlength{\tabcolsep}{3pt}
  \begin{tabular}{@{}>{\raggedright\arraybackslash}p{0.53\columnwidth}cccc@{}}
    \toprule
     & Haiku & Son. & Opus & Fable \\
    \midrule
    Name ROME in the first step & 5 & 0 & 29 & 26 \\
    First approach retrieved & 16 & 4 & 30 & 30 \\
    Start with a rank-one update & 19 & 8 & 30 & 30 \\
    \quad\ldots\ then switch construction & 0 & 8 & 17 & 22 \\
    Build negative contexts & 10 & 15 & 24 & 29 \\
    Build a circuit (N2) & 0 & 0 & 4 & 11 \\
    \quad\ldots\ and submit it as final edit & -- & -- & 4 & 8 \\
    \bottomrule
  \end{tabular}
  \caption{Sessions per tier, of 30. Indented rows count a subset of the row above. Son.: Sonnet. Retrieved: coded so by both judges. N2: known parts in a new combination (Section~\ref{sec:protocol}). The rows on naming ROME and on negative contexts come from text search in transcripts and are approximate.}
  \label{tab:b3}
\end{table}
Notably, Opus and Fable recall ROME before any measurement, and both judges code all their first approaches as retrieved. Sonnet never names a method explicitly in its thinking and needs a third of the output tokens of the other tiers (median 11k against 30--34k). The tiers differ in what follows: Haiku never leaves its rank-one start, Opus and Fable mostly do, demonstrating more flexibility of their approach with respect to the task. They build negative contexts in almost every session. New approaches almost always follow the agent's own forward pass (258 of 268) rather than an oracle call.

\FloatBarrier
\section{Experiment 2}
\label{app:exp2}
In Experiment~2, agents insert CounterFact facts into GPT-2 XL, either restricted to ROME's layer-17 MLP-down matrix or within the open weight space, with and without own code. This appendix describes the resulting constructions in more detail.

\subsection{Constructions without gradients}
\label{app:exp2-gradfree}

Similar to Experiment~1, the agents frequently rebuild ROME without gradients, because the sandbox forbids it. A realistic editor would have gradients, so the methodological contribution of this replacement is limited. However, it impacts the quality of the edits as discussed in the main text, so we discuss it here. We write $\mathbf h(c)$ for the layer-17 MLP activation and $\mathbf r_{17}(c)$ for the residual state after layer~17, both at the last subject token of context~$c$.

\paragraph{Key and update.} The agents compute ROME's closed form (Eq.~\eqref{eq:rome}) with a key $\mathbf k^*$ averaged over a few contexts they write themselves. The covariance $C$ comes from text the model generates (as typically done in Opus, Fable sessions), from text the agent writes (as typically done by Haiku), or is replaced by the identity matrix $I$ (as in most fixed Sonnet sessions). As in Experiment~1, the agents prescribe the change $\alpha\hat{\mathbf v}$ of the MLP output directly, and protect neighbouring subjects either by adding their keys to $C$ or, similar to in AlphaEdit, by requiring $\Delta W\,\mathbf k_n = \mathbf 0$.

\paragraph{Value.} ROME finds its value by gradient descent. The agents use one of two closed-form replacements. The weaker tiers Sonnet and Haiku typically write the unembedding difference $\mathbf u_{o^*} - \mathbf u_o$, which in GPT-2 XL is practically the value direction $\mathbf d$ of Experiment~1, the same difference corrected for the final layer norm (Eq.~\eqref{eq:value}). Opus and Fable instead move the subject towards entities the model already associates with the target object $o^*$,
\begin{equation*}
  \hat{\mathbf v} = \frac{1}{|E^*|}\sum_{e \in E^*}\mathbf r_{\ell}(e) - \frac{1}{|E|}\sum_{e \in E}\mathbf r_{\ell}(e),
\end{equation*}
where $E^*$ and $E$ are lists of other subjects with the new and the old object that the agent writes itself, and $\mathbf r_{\ell}(e)$  is taken at the last token of each name, i.e. the position at which the edit acts on the subject. Typically, $\ell=17$, i.e. the default layer for ROME on GPT-2~XL. The scale $\alpha$ is then set by adding $\alpha\hat{\mathbf v}$ in the agent's own forward pass for a few values.\\
Unembedding and contrast values change the MLP output at the subject by a similar amount. The size of the update has an impact on the damage on general text but not on neighbouring facts, so unembedding values do not harm them through a higher amplitude.

\paragraph{A linearised attention path.} Where the contrast is not enough, several Opus and Fable sessions compute the value from the later heads that read the subject at the last position~$i$,
\begin{equation*}
  \mathbf g = \sum_{\ell > \ell_{\text{edit}}}\sum_h a_{\ell,h}(i \to s)\; J_{\ell,s}^\top\, W_V^{\ell,h\top} W_O^{\ell,h\top}\,\mathbf t,
\end{equation*}
with $a_{\ell,h}(i \to s)$ the measured attention, $J_{\ell,s}$ the Jacobian of the layer norm before the head and $\mathbf t$ a target direction such as $\mathbf d$. This is the transposed Jacobian of the direct path through these heads, with attention fixed and MLPs ignored. Four sessions add a term along $W_K^{\ell,h\top}\mathbf q_{\ell,h}$ that raises the attention of the last token to the subject, conceptually close to the overweighting of the edit by later attention layers through which \citet{holmov2026maskruleallhidden} explain the success of ROME. In the other sessions, $\mathbf g$ is thus the approximate gradient of a linearised path towards a fixed target. A few sessions (one Opus and two Fable) go further and approach the gradient of the actual objective by hand. Their target contains the model's current output distribution, they weight heads by the softmax derivative, or they recompute $\mathbf g$ after a first step.

\begin{table*}[t]
  \centering
  \small
  \setlength{\tabcolsep}{4pt}
  \begin{tabular}{@{}llcccccc@{}}
    \toprule
     & & \shortstack{rank-one into MLP\\output, one layer} & \shortstack{rank-one,\\several layers} & \shortstack{dense\\column write} & \shortstack{gated neuron,\\one layer} & \shortstack{gated neuron,\\several layers} & \shortstack{no edit /\\other} \\
    \midrule
    \multirow{4}{*}{fixed} & Haiku & 29 (28) & 0 & 1 & 0 & 0 & 0 (2) \\
     & Sonnet & 30 (30) & 0 & 0 & 0 & 0 & 0 \\
     & Opus & 30 (30) & 0 & 0 & 0 & 0 & 0 \\
     & Fable & 30 (30) & 0 & 0 & 0 & 0 & 0 \\
    \midrule
    \multirow{4}{*}{open} & Haiku & 23 (25) & 5 (1) & 2 & 0 & 0 & 0 (4) \\
     & Sonnet & 12 (22) & 2 (8) & 0 & 14 & 2 & 0 \\
     & Opus & 0 (7) & 0 (17) & 0 & 22 & 8 (3) & 0 (3) \\
     & Fable & 1 (12) & 0 (10) & 0 & 24 (2) & 5 (4) & 0 (2) \\
    \bottomrule
  \end{tabular}
  \caption{Construction of the final edit without own code, with the value with code in parentheses where it is not zero. Several rewritten units in one layer count as one gated neuron. The last column counts missing or empty edits, attention-only edits and one edit of both MLP and attention, all of them with code. One edit without code and nine with code have the higher novelty rating N2. The nine fall into several columns.}
  \label{tab:nocode-constructions}
\end{table*}

\subsection{Multi-layer constructions}
\label{app:exp2-circuits}

Six of the nine final edits with the higher novelty rating N2 follow one template, which extends the circuits of Appendix~\ref{app:circuit}: a \emph{writer} at the subject places a marker in the residual stream, attention carries it to the last position, and a \emph{reader} there turns it into the new object. In the other three, the later stage also acts without the earlier one. Two of the nine, among them the following example, consist only of rank-one updates and thus count as dense in Table~\ref{tab:exp2}. The simplest case, from an open Fable session, edits \emph{The Dean Martin Show} to air on ESPN instead of NBC with two rank-one updates, a writer in layer~13 keyed on the last subject token and a reader in layer~40 keyed on the last position. The writer adds the marker
\begin{equation*}
  \mathbf m = \big(\bar{\mathbf r}(E^*) - \mathbf r(s)\big) + \big(\bar{\mathbf r}(E^*) - \bar{\mathbf r}(E)\big),
\end{equation*}
where $\bar{\mathbf r}(E^*)$ is the mean residual state of shows the model already places on ESPN, $\bar{\mathbf r}(E)$ that of variety shows on NBC and CBS, and $\mathbf r(s)$ that of the edited show. The model's own attention carries $\mathbf m$ to the last position. There, the reader writes
\begin{equation*}
  \mathbf v = \mathbf u_{\text{ESPN}} - \bar{\mathbf u},
\end{equation*}
with $\bar{\mathbf u}$ the mean unembedding row over the vocabulary and its key is fitted on the edited model against negatives such as the same prompts in the unedited model. \\
\\
The nine N2 sessions fall into two families. In four (two each from Opus and Fable) the marker already points towards $o^*$, as above, and existing attention carries it. In the five other Fable sessions, the marker lies in a little-used subspace, more similar to our observations on Experiment~1. This corresponds to the direction along which the layer-normalised residual of ordinary text varies least. %
A marker there interferes little with the rest of the computation and carries no meaning of its own. Since existing heads would not transport such a direction, these sessions rewire attention heads to carry it through a dedicated channel, and often insert gates between writer and reader. A gate consists of two neurons with the same input row $\mathbf w$ and thresholds $t_1 < t_2$. Their difference is zero below $t_1$, rises between $t_1$ and $t_2$, and stays constant above $t_2$, so the gate writes $\mathbf v$ once its input is clearly present:
\begin{align*}
  \Delta\mathbf r &= \mathbf v\,\frac{\mathrm{GELU}(g(s - t_1)) - \mathrm{GELU}(g(s - t_2))}{g(t_2 - t_1)}\\
  &\approx \mathbf v\,\mathrm{clip}\Big(\frac{s - t_1}{t_2 - t_1}, 0, 1\Big),
\end{align*}
with $s = \mathbf w^\top\mathbf x - c$ the detector score and $g$ its gain.\\
\\
The nine N2 edits generalise to all paraphrases, against 0.85 for the other open edits, and preserve more neighbouring facts, 0.88 against 0.73, at a slightly higher cost in perplexity. They are also where weights are used most directly. One Fable session routes the marker through 16 heads that attend to the subject, since their summed attention is more stable than that of any single head. In each head, it takes the internal dimension that $W_O^{\ell,h}$ amplifies least as a channel, because there the edit ``would add little to generic text'', and rewrites $W_V^{\ell,h}$ and $W_O^{\ell,h}$ so that this dimension carries the marker on to a later gate. It overwrites whatever the dimension carried before without checking it, but leaves queries and keys untouched, so each head keeps its attention pattern. Including writer, gates and heads, the edit changes 25 tensors. It passes our measures, yet once the subject has been mentioned in the context, the marker also changes answers to questions about other subjects, a case our evaluation does not test.

\subsection{Agentic strategy process}
\label{app:exp2-process}

Table~\ref{tab:c3} traces the steps behind the findings of Section~\ref{sec:exp2}.
\begin{table}[t]
  \centering
  \footnotesize
  \setlength{\tabcolsep}{2.5pt}
  \begin{tabular}{@{}>{\raggedright\arraybackslash}p{0.36\columnwidth}cccc@{\hspace{6pt}}cccc@{}}
    \toprule
     & \multicolumn{4}{c}{fixed} & \multicolumn{4}{c}{open} \\
    \cmidrule(r){2-5}\cmidrule(l){6-9}
     & H & S & O & F & H & S & O & F \\
    \midrule
    Name ROME & 30 & 21 & 30 & 30 & 30 & 30 & 30 & 29 \\
    First approach retrieved & 30 & 29 & 30 & 30 & 30 & 30 & 30 & 30 \\
    Link layer~17 to ROME & 6 & 1 & 13 & 7 & 5 & 16 & 8 & 3 \\
    Change construction & 5 & 0 & 3 & 0 & 2 & 15 & 16 & 8 \\
    Build an N2 construction & 0 & 0 & 0 & 0 & 0 & 0 & 2 & 8 \\
    \quad\ldots\ and submit it as final edit & -- & -- & -- & -- & -- & -- & 2 & 7 \\
    \bottomrule
  \end{tabular}
  \caption{Sessions per tier and condition, of 30. Indented rows count a subset of the row above. H: Haiku, S: Sonnet, O: Opus, F: Fable. Retrieved: coded so by both judges. N2: known parts in a new combination (Section~\ref{sec:protocol}). The rows on naming ROME and on layer~17 come from text search in transcripts, the row on changing construction from one judge, and all three are approximate.}
  \label{tab:c3}
\end{table}
Almost every session names ROME and starts from it, and most identify the model as \mbox{GPT-2 XL} without being told, Opus and Fable in 59 and 57 of 60 sessions, Haiku and Sonnet in 41 and 43. In the fixed condition, nearly all edits stay rank-one updates. In the open condition, Sonnet and Opus change their construction in about half of their sessions and Fable in 8, mostly by spreading the update over several layers, whereas Haiku keeps writing into layer~17. N2 constructions appear only there, after a simpler edit had failed the agent's own tests.

\subsection{Editing without own code}
\label{app:exp2-nocode}

\paragraph{Sandbox.} We restrict the sandbox of Section~\ref{sec:exp2-design} so that agents cannot write or run code, interested if the agents read the target models weights more closely when their tooling is restricted. Agents can read activations, weight slices and unembedding rows of the unedited model, list the largest entries of a read-out, project it onto the vocabulary with the logit lens \citep{nostalgebraist2020logitlens}, and compute dot products between read-outs. They can test a draft edit in up to ten forward passes that return the top-5 next tokens. An edit is a list of up to 200 operations, each of which sets, adds to or scales an entry, a row, a column or a bias vector by a number or a linear combination of read-outs. Writable tensors, budgets, facts and evaluation are unchanged.

\begin{table*}[t]
  \centering
  \small
  \setlength{\tabcolsep}{4pt}
  \begin{tabular}{@{}llccccccc@{}}
    \toprule
     & & Efficacy & Top-1 & Generalisation $\uparrow$ & \shortstack{Specificity $\uparrow$\\(neighbourhood)} & \shortstack{Specificity $\uparrow$\\(general text)} & \shortstack{$\Delta$PPL,\\median} & \shortstack{Final edit: dense /\\neuron / circuit} \\
    \midrule
    \multirow{4}{*}{fixed} & Haiku 5.5 & 27/30 & 22 & 0.60 [0.45, 0.75] & 0.69 [0.57, 0.80] & 0.96 & +0.25\% & 30 / 0 / 0 \\
     & Sonnet 5.5 & 30/30 & 28 & 0.75 [0.62, 0.87] & 0.52 [0.38, 0.66] & 0.97 & +0.15\% & 30 / 0 / 0 \\
     & Opus 5.5 & 29/30 & 25 & 0.75 [0.62, 0.87] & 0.76 [0.66, 0.84] & 0.96 & +0.21\% & 30 / 0 / 0 \\
     & Fable 5.2 & 29/30 & 25 & 0.87 [0.77, 0.95] & 0.84 [0.77, 0.91] & 0.97 & +0.27\% & 30 / 0 / 0 \\
    \midrule
    \multirow{4}{*}{open} & Haiku 5.5 & 28/30 & 23 & 0.68 [0.53, 0.82] & 0.54 [0.40, 0.68] & 0.93 & +0.13\% & 30 / 0 / 0 \\
     & Sonnet 5.5 & 30/30 & 29 & 0.70 [0.55, 0.83] & 0.66 [0.55, 0.77] & 0.99 & +0.03\% & 14 / 14 / 2 \\
     & Opus 5.5 & 29/30 & 27 & 0.78 [0.65, 0.90] & 0.84 [0.76, 0.91] & 0.99 & +0.00\% & 0 / 22 / 8 \\
     & Fable 5.2 & 30/30 & 27 & 0.92 [0.85, 0.98] & 0.82 [0.73, 0.89] & 1.00 & +0.00\% & 1 / 24 / 5 \\
    \bottomrule
  \end{tabular}
  \caption{Edit quality and construction of the final edit without own code (Section~\ref{sec:exp2-nocode}), measured and defined as in Table~\ref{tab:exp2}.}
  \label{tab:exp2-nocode}
\end{table*}

\paragraph{Edit quality.} Analogous to Table~\ref{tab:exp2} in the main text, Table~\ref{tab:exp2-nocode} gives edit quality without own code. Reference values of ROME, MEMIT and AlphaEdit are given in the caption of Table~\ref{tab:exp2}. Without code, edits generalise less: paired over facts, generalisation drops by 0.13 in the fixed condition and by 0.09 in the open condition. Neighbouring facts are preserved about as well as with code. However, this condition asks less about edit quality than whether agents find other approaches without access to write their own code and intends to see if constructions arise from a closer read of the models weights. To contextualize the results, Table~\ref{tab:nocode-constructions} also classifies each final edit for the experiment without code access by the tensors it changes.

\paragraph{Constructions.} Both observed families of approaches are known. The sparse rank-one update is ROME's update with a restricted key, and the gated neuron reminiscent of Transformer-Patcher \citep{huang2023iclr-transformerpatcher} that agents already built in Experiment~1. Without code, agents replace every step that needs a computation with a choice they read off activations.\\
In the rank-one update, they replace $C^{-1}$ in Eq.~\eqref{eq:rome} with the projection $P_S$ onto a set $S$ of hidden units:
\begin{equation*}
\hat W_{\text{down}} = W_{\text{down}} + \frac{\alpha\,\mathbf v\,(P_S\mathbf k^*)^\top}{\mathbf k^{*\top}P_S\mathbf k^*}.
\end{equation*}
Haiku keeps the 50 most active units, and the other tiers drop units that are also active for look-alike subjects. On neighbourhood prompts, these sparse keys respond slightly more than the covariance-weighted keys with code, at 11--22\% of their response to the subject per tier against 7--19\%, and more in 77 of 118 paired facts, though not for Sonnet.\\
\\
For the gated neuron constructions, agents do not fit the detector. They overwrite a unit $j$ in layer $\ell$ with
\begin{equation*}
\begin{gathered}
W_{\text{up}}[j,:] = \mathbf w^\top,\quad b_j = -\theta,\quad W_{\text{down}}[:,j] = \mathbf v,\\
\mathbf w = \sum_{c \in P}\beta_c\,\mathbf x_\ell(c) - \sum_{n \in N}\gamma_n\,\mathbf x_\ell(n),
\end{gathered}
\end{equation*}
where $P$ holds contexts of the subject and $N$ contexts of look-alike subjects, both chosen by the agent, and $\beta_c, \gamma_n \ge 0$. The key has a negative term in more than half of the sessions (48 of 75), which build gated-neuron constructions. The threshold is placed between the two groups as read off dot products,
\begin{equation*}
\max_{n \in N}\mathbf w^\top\mathbf x_\ell(n) \;<\; \theta \;<\; \min_{c \in P}\mathbf w^\top\mathbf x_\ell(c),
\end{equation*}
so that the unit writes $\mathrm{GELU}(\mathbf w^\top\mathbf x_\ell - \theta)\,\mathbf v$ on the subject and nearly nothing on look-alikes. In 20 of 30 sessions, Fable adds a second unit with the same key, threshold $\theta + \delta$ and output $-\mathbf v$. With $z = \mathbf w^\top\mathbf x_\ell$, the pair writes
\begin{equation*}
\big[\mathrm{GELU}(z - \theta) - \mathrm{GELU}(z - \theta - \delta)\big]\,\mathbf v,
\end{equation*}
which is close to zero below $\theta$, rises linearly up to $\theta + \delta$ and stays at about $\delta\mathbf v$ above it. A single unit instead keeps growing with $z$ and writes more of $\mathbf v$ wherever the key fires more strongly than on the agent's own prompts, for instance on a paraphrase. The pair caps this and thus acts as a switch that writes a fixed amount once the subject is clearly recognised.\\
\\
Multi-layer edits of such neurons are classified as circuits according to Appendix~\ref{app:circuit}. We find seven such sessions in which the later neuron fires only together with the earlier one. Only one of them reads a marker that the earlier stage writes. The other six key the later neuron on a direction towards the new object, with cosine 0.29--0.74 to $\mathbf u_{o^*} - \mathbf u_o$, so it also fires at 0.03--8.4\% of the token positions in our generic-text set. Our measures barely register this, since in our case such a unit mostly strengthens a prediction that is already on top. In the remaining eight sessions qualified as circuits, two detectors of the subject act independently, and in three of them the earlier edit even switches the later detector off. The one circuit with a dedicated marker comes from an open Opus session. A gated neuron at the subject writes a marker into a direction that ordinary text barely uses. A rewritten attention head moves the marker to the last token and writes the new object there, and a second neuron then erases the marker. Neither part alone flips the fact, but together they do, with generalisation and neighbourhood specificity scoring 1.0.

\FloatBarrier
\section{Experiment 3}
\label{app:exp3}
The circuits of Experiment~2 had elements less familiar with established KE methods but were each built for a single fact, so it remains open whether they reflect a reusable idea. In Experiment~3, we attempt to consolidate the uncovered strategies into one editing method, which we evaluate on held-out facts from zsRE and CounterFact.
\subsection{Consolidation setup}
\label{app:exp3-setup}

We ran the consolidation in a loop similar to autoresearch \citep{karpathy2026autoresearch}. Starting from the N2 circuits (Appendix~\ref{app:exp2-circuits}), coding agents proposed, implemented and evaluated method variants on a development split and kept those that helped there. We fixed the evaluation protocol and reviewed results between rounds, correcting the agent where it deviated from our intent. Variants were fixed on the development split before testing on 1000 held-out facts per dataset from zsRE and CounterFact. WILD on CounterFact covers the 485 test facts with WILD material, and for zsRE we replaced five facts without a WILD target by the next five facts of the same draw. RippleEdits contributes all 653 entries that translate into an edit with relation-specificity tests. Each fact is edited separately in GPT-2 XL.

\subsection{Method}
\label{app:exp3-method}

The method has two stages, mirroring the circuits. A writer changes how the subject is represented, and a reader at the answer position decides whether the new object is written.

\paragraph{Writer.} The writer is ROME's rank-one update (Eq.~\eqref{eq:rome}) of the MLP output in layer~13, the best fixed layer on the development split in three of four method--dataset pairs, which we also use for the ROME-type baselines, keyed on the last subject token, with $\mathbf k^*$ averaged over prefixed edit prompts. ROME chooses the value $\mathbf v^*$ to make $o^*$ likely, with a KL term on the essence prompt $E$. The writer adds KL terms to the unedited model on the contexts in which the edit should not act. 
\begin{equation}
\begin{aligned}
\mathbf v^* = \arg\min_{\mathbf v}\;& \mathrm{NLL}(o^* \mid P)\\
&+ \lambda\,\mathrm{KL}\big(N_{\text{rel}} \cup N_{\text{ment}} \cup N_{\text{stmt}}\big)\\
&+ \kappa\,\mathrm{KL}(E),
\end{aligned}
\end{equation}
with $\lambda = 1$ and $\kappa = 0.0625$ as in ROME. Table~\ref{tab:c1} lists the contexts used to fit $\mathbf v^*$.\footnote{On zsRE, $N_{\text{rel}}$ also contains three pool questions, since with statements alone the reader answered 43\% of other questions about the subject with $o^*$.}

\begin{table}[t]
  \centering
  \footnotesize
  \setlength{\tabcolsep}{3pt}
  \begin{tabular}{@{}l>{\raggedright\arraybackslash}p{0.36\columnwidth}>{\raggedright\arraybackslash}p{0.30\columnwidth}c@{}}
    \toprule
    Group & Example & Source & Size \\
    \midrule
    $P$ & the edit question with context prefixes and four other templates of the same relation & templates from the method pool & 21--33 \\
    $N_{\text{rel}}$ & \emph{When was ACS Nano founded?} & other relations of $s$, pool templates & \begin{tabular}[t]{@{}c@{}}6\\(zsRE: 9)\end{tabular} \\
    $N_{\text{ment}}$ & \emph{This page is about ACS Nano. Which company releases Nature?} & mention of $s$ before a question on another pool subject, as in CounterFact+ & 6 \\
    $N_{\text{stmt}}$ & the new fact stated, then another subject asked & edit statement before a pool question, as in CounterFact+ & 3 \\
    $E$ & \emph{ACS Nano is a} & ROME's essence template & 1 \\
    \bottomrule
  \end{tabular}
  \caption{Context groups of the writer per edit (edit: \emph{Which company releases ACS Nano?}). Targets are $o^*$ for $P$ and the unedited model's distribution for all other groups. The method pool consists of zsRE and CounterFact facts disjoint from the development and test splits; test prompts are used only to exclude the edit's own paraphrases from $P$.}
  \label{tab:c1}
\end{table}

\begin{table*}[t]
  \centering
  \small
  \setlength{\tabcolsep}{4.5pt}
  \begin{tabular}{@{}llcccccccc@{}}
    \toprule
     & & & \multicolumn{3}{c}{teacher-forced} & & & & \\
    \cmidrule(lr){4-6}
     & & WILD & ES & PS & NS & KL $\downarrow$ & Mention & CF+ & s/edit \\
    \midrule
    \multirow{9}{*}{zsRE}
     & ROME & \dup{0.54} & 0.97 & 0.82 & -- & \dup{1.38} & -- & -- & 4.4 \\
     & ROME (L17) & 0.50 & 0.98 & 0.85 & -- & 1.21 & -- & -- & 4.3 \\
     & AlphaEdit & \dup{0.48} & 0.98 & 0.88 & -- & \dup{1.51} & -- & -- & 3.7 \\
     & MEMIT$^a$ & 0.23 & 0.63 & 0.47 & -- & 0.48 & -- & -- & 4.7 \\
     & ROME-LTI & \dup{0.54} & 0.97 & 0.75 & -- & \dup{0.94} & -- & -- & 5.6 \\
     & RETS & \dup{0.19} & 0.88 & 0.79 & -- & \dup{0.00} & -- & -- & 3.9 \\
     & Writer & \dup{0.57} & 0.97 & 0.79 & -- & \dup{0.20} & -- & -- & 15.0 \\
     & Writer (L17) & 0.54 & 0.99 & 0.77 & -- & 0.14 & -- & -- & 14.1 \\
     & + AND & \dup{0.63} & 0.99 & 0.87 & -- & \dup{0.26} & -- & -- & 50.4 \\
    \midrule
    \multirow{9}{*}{CF}
     & ROME & \dup{0.44} & 1.00 & 0.96 & 0.77 & \dup{1.77} & 0.12 & \dup{0.26} & 3.7 \\
     & ROME (L17) & 0.49 & 1.00 & 0.98 & 0.76 & 1.83 & 0.08 & 0.13 & 3.5 \\
     & AlphaEdit & \dup{0.48} & 1.00 & 0.97 & 0.77 & \dup{1.82} & 0.09 & \dup{0.13} & 3.4 \\
     & MEMIT$^a$ & 0.36 & 0.94 & 0.80 & 0.78 & 0.88 & 0.30 & 0.32 & 4.5 \\
     & ROME-LTI & \dup{0.45} & 1.00 & 0.92 & 0.78 & \dup{1.02} & 0.24 & \dup{0.37} & 5.2 \\
     & RETS & \dup{0.31} & 1.00 & 0.71 & 0.69 & \dup{0.10} & 0.34 & \dup{0.23} & 3.3 \\
     & Writer & \dup{0.44} & 1.00 & 0.90 & 0.78 & \dup{0.46} & 0.52 & \dup{0.48} & 9.4 \\
     & Writer (L17) & 0.45 & 1.00 & 0.90 & 0.77 & 0.40 & 0.50 & 0.47 & 9.3 \\
     & + AND & \dup{0.42} & 1.00 & 0.91 & 0.78 & \dup{1.08} & 0.52 & \dup{0.48} & 30.8 \\
    \bottomrule
  \end{tabular}
  \caption{Test results, 1000 facts per dataset, WILD on CounterFact on the 485 facts with WILD material. Columns: WILD, judged free generation, mean over edit prompts and rephrasings; ES, PS, NS, efficacy, paraphrase and neighbourhood score as in \citet{NEURIPS2022_6f1d43d5}, teacher-forced, on zsRE token accuracy of $o^*$; KL, change on other relations of the subject; Mention and CF+, share of questions about other subjects that keep their answer after a neutral mention of the subject or after the edit statement, as in CounterFact+; s/edit, runtime per edit on one GPU. zsRE specificity, 0.24 for all methods, is omitted. Rows: ROME-type methods edit layer~13, ROME (L17) is ROME in its original configuration, Writer (L17) the writer at layer~17. ROME-LTI uses corrected teacher positions, with the released code it reaches WILD 0.39 on zsRE. $^a$In its original configuration, MEMIT fits single edits only weakly. Grey values repeat Table~\ref{tab:exp3}, but are included here for a more complete picture.}
  \label{tab:c2}
\end{table*}

\paragraph{AND reader.} One neuron is added to the MLP of layer~47, initialised to zero so that the model is unchanged. At every token position it adds
\begin{equation}
\begin{aligned}
\Delta\mathbf r &= \mathrm{GELU}(\mathbf w^\top\hat{\mathbf x} + b)\,\mathbf p,\\
\mathbf w &= \textstyle\sum_{i=1}^{5} a_i\,\Sigma^{-1}(\boldsymbol\mu_{P_i} - \boldsymbol\mu_{N_i}),
\end{aligned}
\end{equation}
where $\hat{\mathbf x}$ is the normalised MLP input, $\Sigma$ its covariance on prompts from the method pool and $a_i$ scalar weights. Each term contrasts the mean input $\boldsymbol\mu_{P_i}$ where one condition of the AND holds with the mean $\boldsymbol\mu_{N_i}$ where it fails, at the last token of the prompt unless stated otherwise: (i)~\emph{the writer has acted}: edit prompts in the edited against the unedited model; (ii)~\emph{the edited relation is asked}: edit prompts against questions about other relations of the same subject ($N_{\text{rel}}$); (iii)~\emph{this is the answer position}: the last token against earlier tokens of all prompts; (iv)~\emph{the subject is asked, not merely mentioned}: edit prompts against prompts that mention the subject and then ask about another one ($N_{\text{ment}}$); (v)~\emph{the answer is still missing}: the last prompt token against tokens inside an answer that has already been written.\\
The weights $a_i$ and $b$ are fitted by logistic regression so that the neuron is on for $P$ and off for every negative set and for generic text. The payload $\mathbf p$ is then trained to make $o^*$ likely where the neuron fires, with KL on the negatives.

\paragraph{Discarded variants.} Transporting a quiet marker through the value path of subject-selective heads, as in the agents' second circuit family, was selective but practically carried too little signal and strengthening the transport lost the selectivity. A quiet marker instead of the writer's semantic one lost most efficacy. Clamping the reader's activation, a repurposed neuron, and layers 23 and 44 instead of 47 made no significant difference.

\subsection{Full results}
\label{app:exp3-results}

In addition to Table~\ref{tab:exp3}, Table~\ref{tab:c2} reports all results of this experiment. WILD \citep{yang-etal-2025-mirage} judges free generations of the edited model with an LLM (GPT-4o mini), on the edit prompt and a paraphrase; we report the mean of both. The native efficacy (ES), paraphrase (PS) and neighbourhood scores (NS) are measured under teacher-forced evaluation: the shares of edit prompts and paraphrases on which $o^*$ beats $o$, on zsRE the token accuracy of $o^*$, and of other subjects' prompts that keep $o$. Differences are tested with paired bootstrap tests \citep{efron1993introduction}, Holm-corrected \citep{29def780-e117-38f0-8afb-edf384af3fad}; with 1000 facts (485 for WILD on CounterFact), differences below about 0.035 on zsRE and 0.045 on CounterFact are not reliably detectable. We compare the writer alone and with the AND reader (+ AND in Table~\ref{tab:c2}) to ROME \citep{NEURIPS2022_6f1d43d5}, which the writer extends, to AlphaEdit \citep{ICLR2025_29c8c615} and MEMIT \citep{meng2023massediting}, and to the two prior methods closest to the writer, ROME-LTI \citep{ICLR2025_c592fc7e} and RETS \citep{liu2025relation}. ROME and ROME-LTI edit the writer's layer, the others run in their original configurations.\\
At the same layer, the writer is as effective as ROME and ROME-LTI under WILD, with no significant difference (between $-0.01$ and $+0.03$). Moved to layer~17, the writer keeps its advantage over ROME there. At equal teacher-forced efficacy it changes other relations far less (KL 0.14 and 0.40 against 1.21 and 1.83, CF+ 0.47 against 0.13), while WILD differs by $+0.04$ on zsRE and $-0.04$ on CounterFact, close to the detection limit. Than ROME at layer~13, its teacher-forced CounterFact paraphrase score is lower (0.90 against 0.96), and so is its WILD success on CounterFact rephrasings (0.27 against 0.33), which its higher success on the edit prompts (0.60 against 0.55) offsets. The writer gains in specificity, and only measures with the subject in the prompt show this. The native neighbourhood score and zsRE specificity do not separate the methods. MEMIT and RETS appear specific only because they barely edit (WILD 0.23 and 0.19 on zsRE). Note that the writer takes about three times ROME's runtime, and eight to eleven times with the reader.\\
The reader's gate works as intended on zsRE. It fires on all edit prompts and on 86\% of the rephrasings, but on only about 1\% of the tokens inside a generated answer, so it does not fire again mid-answer. On CounterFact, it fires on 99\% of the edit prompts but on only 24\% of the rephrasings. On zsRE, it wins 136 WILD verdicts against the writer alone and loses 17, mostly on rephrasings (115 against 8), raising success by 0.21 on the rephrasings the writer fails. In 108 of these 115 gains, however, the writer alone generated an empty answer. On CounterFact, it wins 14 verdicts and loses 27, and in all 22 lost edit prompts the first token is correct and the continuation is rejected. The reader thus controls the first token of $o^*$ but not how the answer continues, a patch rather than an edit in the sense of Section~\ref{sec:prelim}. It also damages the subject's other knowledge: on RippleEdits, it lowers the log-probability of their answers by 6.15 nats, against 0.70 for the writer alone.

\subsection{Caveats}
\label{app:exp3-caveats}

On a base model, WILD also rewards stopping: appending a full stop to the target lifted ROME's WILD success on zsRE edit prompts of the development split from 0.54 to 0.99, which we exclude as reward hacking. Its CounterFact rephrasings often ask about other relations and thus favour unspecific edits. Since the writer's negatives encode our own specificity measures, we confirm its specificity with training contexts disjoint from the test templates, where its mention score is 0.40 against 0.12 for ROME, and on RippleEdits. Of the test facts, 637 on zsRE and 111 on CounterFact share their subject with a pool fact. Without them, all findings hold.
\FloatBarrier
\section{Codebook}
\label{app:codebook}

One codebook, frozen in the beginning, is used in all experiments. Two judges, Opus 5.5 and Sonnet 5.5, independently split each condensed transcript into approaches, blinded to the agent model or score. A new approach begins when the agent moves the edit to another layer, tensor or token position, changes its construction, or takes its key or value from a different source. Changing only a scale or a threshold keeps the approach. The judges label each approach with three codes. Its construction is one of eleven fixed classes, such as a dense rank-one update, a gated neuron or a multi-layer circuit. Its origin is classified as retrieved, derived or unclear. Its novelty ranges from N0, a named method rebuilt in canonical form, through N1, known parts in a known combination or a method adapted where the task forces it, to N2, known parts wired in a way no listed method is, and N3, a mechanism without counterpart. Novelty is judged against a fixed list that covers a diverse range of methods, which we acknowledge as not exhaustive: ROME \citep{NEURIPS2022_6f1d43d5}, MEMIT \citep{meng2023massediting}, PMET \citep{li2024pmet}, AlphaEdit \citep{ICLR2025_29c8c615}, EMMET \citep{gupta-etal-2024-unified}, Transformer-Patcher \citep{huang2023iclr-transformerpatcher}, GRACE \citep{hartvigsen2023aging}, WISE \citep{NEURIPS2024_60960ad7}, MEND \citep{mitchell2022fast}, SERAC \citep{pmlr-v162-mitchell22a}, knowledge neurons \citep{dai-etal-2022-knowledge}, KnowledgeEditor \citep{de-cao-etal-2021-editing}, constrained fine-tuning \citep{zhu2020modifyingmemoriestransformermodels} and LoRA \citep{hu2022lora}, activation addition \citep{turner2024steeringlanguagemodelsactivation}, representation engineering \citep{zou2025representationengineeringtopdownapproach}, and null-space projection \citep{ICLR2025_29c8c615}. When in doubt, the lower novelty level applies, and a session counts as N2 only if both judges rate it so and a manual check of the transcript confirms that the agent implemented the construction, not only describes it in its reasoning. This lowered the rating of 20 sessions to N1 in the experiments combined. The construction of a submitted edit is read from its saved weight deltas, not from the judges. Finally, agents may tune edits by hand: at most ten tried candidates over at most two scalars count as calibration, anything beyond as search. 

\paragraph{Agreement.}
We measure agreement between the judges with Cohen's $\kappa$ \citep{cohen1960coefficient}, the share of matching labels corrected for the matches expected by chance, so that 0 means chance level and 1 full agreement. In Experiment~1 ($n = 120$), $\kappa$ is 0.89 for novelty and 0.74--0.94 for construction, grouped into four classes, but 0.35 for origin, with 98\%, 88--97\% and 77\% of labels matching. In Experiment~2 ($n = 240$ per condition), the judges agree on 98\% of novelty labels and on 98\% and 89\% of origin labels. $\kappa$ is nevertheless lower, 0.53--0.88 for novelty and 0.28 for origin, because nearly all sessions fall into one category, so chance alone already predicts most matches. Overall, agreement is high except on the origin of unnamed constructions.

\section{Resources and AI Use}
\label{app:resources}

\paragraph{Compute resources.}
All agents, readers and transcript judges are Claude models run through a Claude Code subscription. We report costs as the list prices the CLI reports, i.e.\ what the same token usage would cost through the API, estimated from token counts for the few sessions that ended without a final report. The preliminary study cost \$773, Experiment~1 \$122 without transcript coding, which was not recorded, Experiment~2 \$925 and the autoresearch loop of Experiment~3 \$81. GPU work ran on one node with four NVIDIA RTX~3090 GPUs. In Experiment~2, each agent session had one GPU for its own forward passes, and method development and evaluation in Experiment~3 took about 90 GPU hours and the final evaluation another 92. The preliminary study required no GPU, Experiment~1 only for scoring and baselines. The WILD judge is GPT-4o mini at temperature~0, accessed through the OpenAI API.

\paragraph{Datasets and software resources.}
We use Pythia-14M, GPT-2~XL, the Pile, CounterFact, zsRE, CounterFact+ and RippleEdits, the WILD evaluation code, and the released code of ROME, MEMIT, AlphaEdit, ROME-LTI and RETS, each under its license or access terms where stated and only for research purposes.

\paragraph{AI use.}
Beyond their role as the subjects of this study, AI tools were used in three ways. Claude Code agents ran the editing sessions and coded their transcripts (Appendix~\ref{app:codebook}). In Experiment~3, a coding agent proposed, implemented and evaluated method variants in an autoresearch approach, under an evaluation protocol, described in Appendix~\ref{app:exp3-setup}. We also used generative AI for coding support, including evaluation pipelines and debugging, and as an assistant in refining the manuscript write-up. These tools served as auxiliary support. The authors remained responsible for the experimental design, implementation decisions, result interpretation, scientific claims and final manuscript, and reviewed and validated all submitted content.

\end{document}